\documentclass[11pt]{article}
\usepackage[preprint]{acl}
\usepackage{times,latexsym}
\usepackage[T1]{fontenc}
\usepackage[utf8]{inputenc}
\usepackage{microtype,inconsolata}
\usepackage{graphicx,booktabs,amsmath,amssymb}
\usepackage{tikz}
\usetikzlibrary{arrows.meta,plotmarks}
\definecolor{ink}{HTML}{19364A}
\definecolor{muted}{HTML}{445C6B}
\definecolor{rulegrey}{HTML}{BECCD3}
\definecolor{fly}{HTML}{A1471B}
\definecolor{sing}{HTML}{006F70}
\newcommand{\best}[1]{\textbf{#1}}
\newcommand{\method}{CPVC}
\newcommand{\ip}[2]{\langle #1,#2\rangle}
\newtheorem{proposition}{Proposition}

\title{Story Visualization with Object-State Tracking\\and Cross-Page Verb Contrasts}

\author{
  \textbf{Xiyang Zhang\textsuperscript{1,2}},
  \textbf{Yuanhe Tian\textsuperscript{2,3}\thanks{Corresponding author.}},
  \textbf{Quanming Yao\textsuperscript{4}},
  \textbf{Hongzhi Wang\textsuperscript{1}}\\
  \textsuperscript{1}Harbin Institute of Technology, Harbin, China \\
  \textsuperscript{2}Zhongguancun Academy, Beijing, China\\
  \textsuperscript{3}Zhongguancun Institute of Artificial Intelligence, Beijing, China\\
  \textsuperscript{4}Tsinghua University, Beijing, China\\
  \\
  \texttt{s-zhangxiy24@bza.edu.cn}, \texttt{tianyuanhe@zgci.ac.cn}\\
  \texttt{qyaoaa@tsinghua.edu.cn}, \texttt{wangzh@hit.edu.cn}\\
}

\begin{document}
\maketitle

\begin{abstract}
Story visualization turns a sequence of sentences into a sequence of illustrations, helping readers follow events and children retell stories. Yet sentences rarely state what each picture must show: events can preserve, change, or reverse an object's state, and characters can act differently in similar settings. Existing generators reuse features, drafts, or portraits to preserve appearance, but reused history can carry an outdated state forward, while overall page matching can succeed even when both pictures favor the same action. Reliable illustration therefore requires answering two questions: when two stories starting in different states should converge on the same object state, and how to depict each page's action. For the first, we update an object's state only when an event concerns it and contrast the predicted state with its opposite during generation; for the second, cross-page verb contrasts (CPVC) revise a visual reference and prompt. In paired stories, local updates select more images with intended poses and states than rereading the full history, and in complete books CPVC improves page--action matching.
\end{abstract}

\section{Introduction}
\begin{figure}[t]
\centering
\setlength{\tabcolsep}{1pt}
\begin{tabular}{@{}cccc@{}}
\multicolumn{2}{c}{\footnotesize First two pages}&\multicolumn{2}{c}{\footnotesize Alternative endings}\\
\cmidrule(lr){1-2}\cmidrule(lr){3-4}
\footnotesize Sits & \footnotesize Kneels & \footnotesize Ignores & \footnotesize Complies\\
\includegraphics[width=.234\columnwidth]{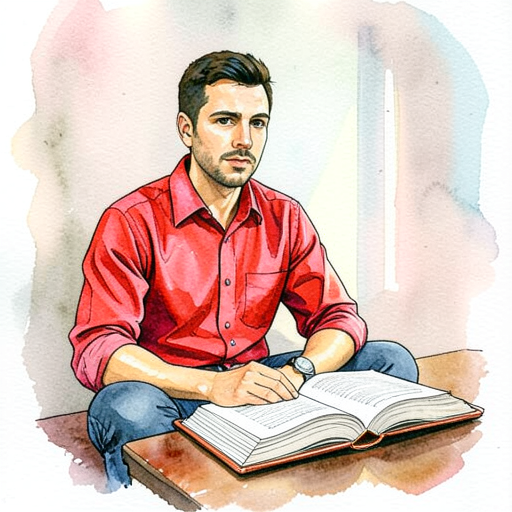} &
\includegraphics[width=.234\columnwidth]{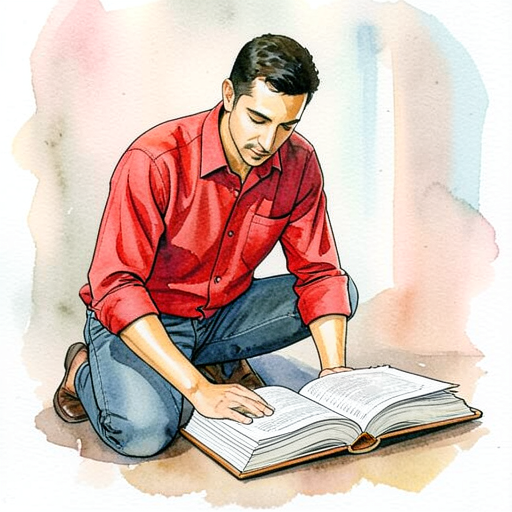} &
\includegraphics[width=.234\columnwidth]{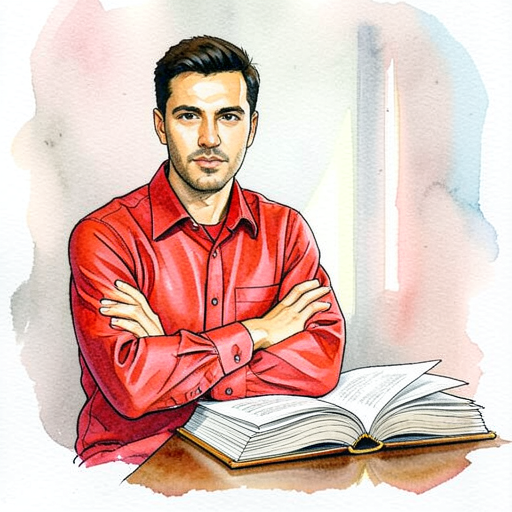} &
\includegraphics[width=.234\columnwidth]{cases/park-1-2.png}\\
\includegraphics[width=.234\columnwidth]{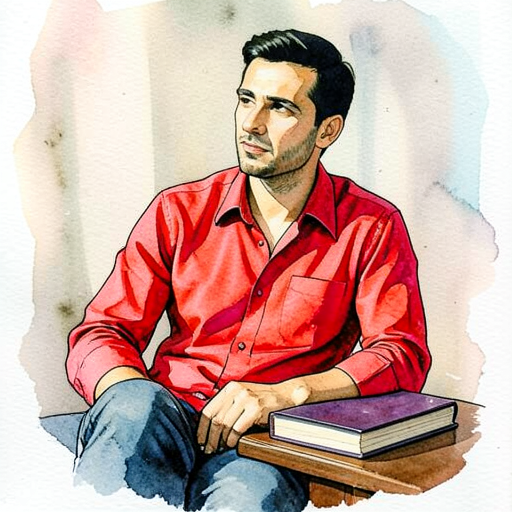} &
\includegraphics[width=.234\columnwidth]{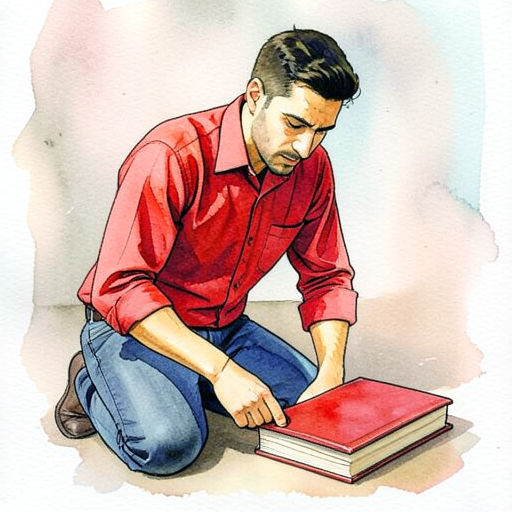} &
\includegraphics[width=.234\columnwidth]{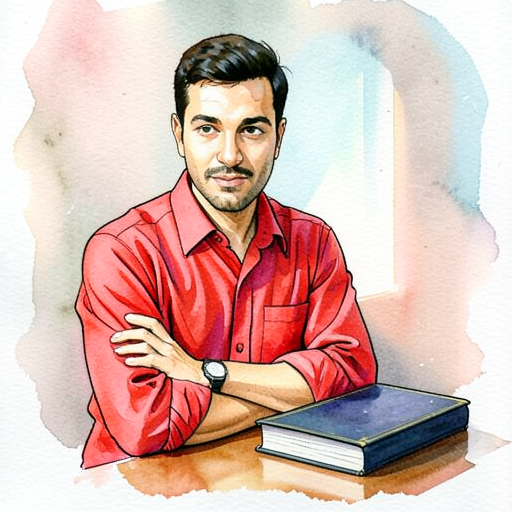} &
\includegraphics[width=.234\columnwidth]{cases/park-1-2.png}
\end{tabular}
\caption{The man is asked to open a book. The top row starts with it open; the bottom row starts with it closed. A friend closes a laptop, then asks him to open the book if necessary. The last two columns show ignoring the request and complying. In the top row both endings should show the book open, so identical prompts share a drawing; in the bottom row the ending depends on his response.}
\label{fig:leader}
\end{figure}

Story visualization turns a sequence of sentences into a sequence of illustrations \citep{storygan,visualstories}; the pictures help readers follow events between scenes \citep{visualnarrative} and support children's story retelling \citep{storyeducation}. Sentences, however, often omit the state carried across pages. In Figure~\ref{fig:leader}, a friend closes a laptop, then asks the man to open a book; the laptop does not affect the book. An open book stays open whether he ignores or complies, while a closed book stays closed if he ignores the request but opens if he complies. The request alone does not specify the next page's state.

Story generators use earlier images to resolve references \citep{storygptv,recap} or reuse drafts, portraits and descriptions to preserve appearance \citep{storyiter,elect,sidecar}. Reuse preserves appearance \citep{props} but can carry an outdated state forward; current mechanisms do not decide which events change state. A related problem concerns action: in complete books, a character may sing in a palace on one page and fly above a street on another. Setting alone can identify the page; overall page matching may then succeed while both pictures favor the same action. Such errors escape aggregate scores yet change the story the pictures tell.

Two questions follow: when should two stories converge on the same object state, and how should their illustrations differ in action? For the first, we construct paired stories with different initial states and a shared continuation; a text reader updates the object's state only when an event concerns the object, and state guidance contrasts the predicted state with its opposite. For the second, cross-page verb contrasts (CPVC) place each action in other pages' frames and revise the visual reference and prompt.

In paired stories, local updates select more images with the intended poses and states than rereading the full history, while generation-time guidance alone helps less. In complete books, CPVC improves page--action matching, especially when drafts pass overall matching but fail per-page action checks. Our contributions are:
\begin{itemize}
\item We construct paired stories in which a character's response to a request determines whether two object states should converge.
\item We separate event relevance from state change and trace how local updates and state guidance affect predictions and illustrations.
\item We show how page matching can conceal a missing action, introduce CPVC, and derive Uniform, a minimum-norm visual-reference revision that separates competing actions.
\end{itemize}

\section{Related Work}
\paragraph{Tracking events in text.} Entity-state tracking asks when procedural facts change and how changes propagate \citep{propara,implicitstates,trip,kazeminejad}, supporting counterfactual rewriting, contradiction detection and negation \citep{timetravel,facttrack,mcst}. These methods evaluate text, not whether an illustration preserves an implicit state; we study that visual question.

\paragraph{Visual continuity.} Story visualization methods maintain continuity through shared features or attention \citep{consistory,zhou2024storydiffusion,contextualstory} or joint scene and character planning \citep{canvas,entitystory,s2ed,storystate}, while KathaTrace probes transitions at a fixed pose \citep{kathatrace}. They target appearance, not state persistence or page-specific action; we address both.

\paragraph{World models.} Video world models predict future states \citep{vjepa2,pastwm}, and benchmarks evaluate visual change \citep{oscbench,imagetime}. PROPS and WorldState-Bench vary visual history or hidden state \citep{props,worldstate}. They test sensitivity to a history, not convergence; our paired stories make convergence the target.

\paragraph{Action control.} Text-to-image methods control actions through prompt refinement \citep{act2i,prism}, interaction modeling \citep{verbdiff}, negative guidance \citep{perpneg,nag,orthneg,npc}, or counterfactual inference \citep{cidiff}. They act on one prompt or image; we build a script-level contrast to separate actions across pages.

\begin{figure*}[t]
\centering
\includegraphics[width=\textwidth]{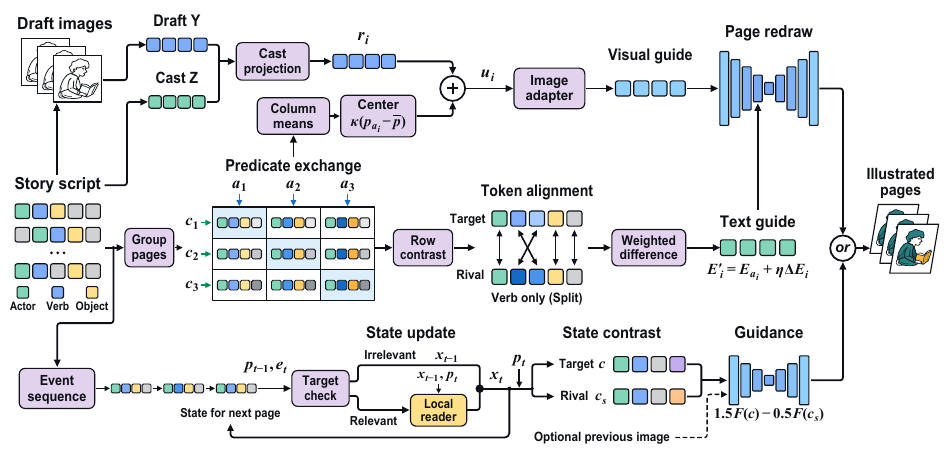}
\caption{Two ways to construct a contrast. For a recurring character, \method{} (top) places each action in each sentence frame. Averaging down a column gives an action vector for the visual reference. Comparing entries in a row guides the text prompt. For lasting effects (bottom), we track the object's state and contrast it with its opposite.}
\label{fig:method}
\end{figure*}

\section{Method}
\label{sec:method}
We build each illustration from a draft and two complementary kinds of contrast (Figure~\ref{fig:method}). For lasting effects, state tracking predicts the object's state through relevant events and supplies a target for state guidance (Section~\ref{sec:carry}). For recurring characters, cross-page verb contrasts (\method{}) separate actions by revising the visual reference (Sections~\ref{sec:contexts}--\ref{sec:projection}) and the text prompt (Section~\ref{sec:transfer}). Section~\ref{sec:diagnosis} introduces the diagnostic for whether a rendered page reflects its action.

\subsection{Tracking the effects of an event}
\label{sec:carry}
We assume a target object, two possible states and event boundaries are given. A language model predicts the initial state $x_1$ from the opening. Page $t$ follows an event passage $e_t$ and depicts the pose described by sentence $p_t$.

\paragraph{Event relevance.} The \emph{Target} relevance check uses the previous pose description $p_{t-1}$ to determine whether $e_t$ concerns the target object. We omit $p_t$ from this check because it names the book even after an unrelated event, such as closing a laptop.

For relevant events ($m_t=1$), the \emph{Local} reader sees \emph{Initially, the book is $s$} followed by $p_{t-1},e_t,p_t$. We average logits over both answer orders and take the higher-scoring state as $h_t(s)$. Ties count as errors. The update is
\begin{equation}
 x_t=\begin{cases}
 x_{t-1} & m_t=0,\\
 h_t(x_{t-1}) & m_t=1 .
 \end{cases}
 \label{eq:update}
\end{equation}
\paragraph{Propagation of state differences.} At inference we use the last predicted state. To analyze the update $f_t$ in Eq.~\ref{eq:update}, we evaluate it on both possible inputs. For two histories with the same local context and no ties, let $\Delta_t=x_t^{(1)}-x_t^{(0)}$. Since $f_t(s)=f_t(0)+s[f_t(1)-f_t(0)]$ for binary $s$, subtracting the two outputs gives
\begin{equation}
 \Delta_t=\Delta_{t-1}\,[f_t(1)-f_t(0)].
 \label{eq:merge}
\end{equation}
The multiplier is $1$ for persistence, $0$ for a fixed outcome and $-1$ for reversal. If the laptop event erases the difference, the states remain equal under any shared update, even a correct reading of the ignored request.

\paragraph{Drawing the scene.} We describe the pose $p_t$ and the predicted state $x_t$ in a prompt $c$. A second prompt $c_s$ keeps the pose but reverses the state. At each step, our \emph{State} rule evaluates both prompts at the same noise and time and uses the velocity
\begin{equation}
 F(c)+\tfrac12\big(F(c)-F(c_s)\big).
 \label{eq:cross}
\end{equation}
When the previous image serves as a reference, we can also put its pose in $c_s$. This contrasts kneeling by an open book with sitting by a closed one.

\subsection{Contrasting actions across pages}
\label{sec:contexts}
For complete books, the script supplies alternative actions. A nightingale might sing in a palace and fly above a street. Placing each verb in both sentences separates the action from its setting.

Using Stanza \citep{stanza}, we group pages by cast, subject and voice. For page $i$, let $c_i[a]$ be its sentence frame with action $a$, its particles, modifiers and objects inserted and inflection adjusted (Appendix~\ref{app:text}). For a group $G$ of $n$ pages and a frozen text encoder $T$ with unit outputs, the column mean is
\begin{equation}
  p_a=\frac1n\sum_{i=1}^n T(c_i[a]).
  \label{eq:column}
\end{equation}
The contrast $q_G=p_a-p_b$ cancels additive effects of setting. Verb--argument interactions can remain. Repeated actions contribute once per occurrence.

\subsection{Revising the visual reference}
\label{sec:projection}
We first draw a draft for each page. To share information about recurring characters, we regress the draft vectors $Y$ on a matrix $Z$ with an intercept and a binary column per recurring subject head. Text and image features both use CLIP. The initial reference retains a fraction $\rho$ of the page-specific residual:
\begin{equation}
 R=HY+\rho(I-H)Y,\quad H=ZZ^+ .
 \label{eq:base}
\end{equation}
Here $Z^+$ is the pseudoinverse and $r_i$ is row $i$ of $R$. The fitted values $HY$ capture what the cast predicts about the draft. Since every page in a group has the same cast, a correction that sums to zero within each group preserves $Z^\top R=Z^\top Y$ (Appendix~\ref{app:dual}).

\paragraph{Separating actions.}
\label{sec:price}
Let $A$ have rows $p_{a_i}^\top$ with mean $\bar p$. We seek the smallest correction $J$ in Frobenius norm that makes the intended pairing outscore every reassignment $\pi A$. For $\kappa>0$, and for every permutation $\pi$, summing inner products over pages, we require
\begin{equation}
 \ip{J}{A-\pi A}\ge\tfrac{\kappa}{2}\|A-\pi A\|_F^2
 \label{eq:uniform}
\end{equation}
The unique minimizer gives the \emph{Uniform} reference for page $i$ (Appendix~\ref{app:proof}):
\begin{equation}
 u_i=r_i+\kappa(p_{a_i}-\bar p).
 \label{eq:uniformsol}
\end{equation}
This increases separation along $q_G$ by $\kappa\|q_G\|^2$ without moving the group mean. If earlier pages and drafts are permuted while the last page is fixed, its reference is unchanged (Appendix~\ref{app:reversal}). The state update in Eq.~\ref{eq:update} retains the order information that averaging loses.

\subsection{Contrasting prompts within a page}
\label{sec:transfer}
Let $E_b$ encode page $i$'s sentence with action $b$. Each occurrence in $J_i=\{j:c_i[a_j]\ne c_i[a_i]\}$ adds $\kappa/n$ to the weight $w_b^*$ of its wording $b$. Different phrase lengths can misalign tokens. We align tokens by squared distance \citep{karris}. For a fixed query, this minimizes our bound on attention changes (Appendix~\ref{app:comparisons}). For matched tokens or pooled vectors $\tilde E_b$, we use
\begin{equation}
 E'_i=E_{a_i}+\eta\,\frac{\sum_b w^*_b(E_{a_i}-\tilde E_b)}{\max(1,\mathbf1^\top w^*)}.
 \label{eq:transfer}
\end{equation}
We redraw page $i$ with $E'_i$ and an image adapter applied to $u_i$ \citep{ip}. Ungrouped pages retain $r_i$ and their text.

\paragraph{Scope of substitution.} \emph{Split} changes only the verb in the prompt. Given \emph{holding a cup} and \emph{dropping a book}, it contrasts \emph{holding a cup} with \emph{dropping a cup}, while the visual guide retains both full actions. Let $H_i\subseteq J_i$ index occurrences of other lemmas that change the inflected wording. Each receives weight $|J_i|/(n|H_i|)$, preserving Uniform's total weight at $\kappa=1$; an empty $H_i$ leaves the prompt unchanged.

\paragraph{Combining contrasts.} In the \emph{Dual} variant, we also emphasize the pose. A third prompt $c_a$ replaces the pose verb with \emph{is} and retains the state. We add to $F(c)$
\begin{equation}
 D_F(c)=\tfrac12\big(F(c)-F(c_s)\big)
       +\tfrac12\big(F(c)-F(c_a)\big).
 \label{eq:joint}
\end{equation}
We hold the latent and any portrait fixed. For adapters, these contrasts give visual and text inputs $r+D_T(c)$ and $E_c+\eta D_E(c)$.

\begin{table*}[t]
\centering\footnotesize
\setlength{\tabcolsep}{2pt}
\begin{tabular*}{\textwidth}{@{\extracolsep{\fill}}lrrrrrrrrrr@{\hspace{8pt}}rrrrrr@{}}
\toprule
 & \multicolumn{10}{c}{8B text reader} & \multicolumn{6}{c}{32B text reader}\\
\cmidrule(lr){2-11}\cmidrule(lr){12-17}
 & & \multicolumn{6}{c}{Same seed} & \multicolumn{3}{c}{Different seeds} & & \multicolumn{2}{c}{Same seed} & \multicolumn{3}{c}{Different seeds}\\
\cmidrule(lr){3-8}\cmidrule(lr){9-11}\cmidrule(lr){13-14}\cmidrule(lr){15-17}
Reading strategy & Txt & Do & Skip & Exp & CFG & State & Ref & Req & CFG & State & Txt & CFG & State & Req & CFG & State\\
\midrule
Prefix & 7 & 15 & 13 & 2 & 2 & 2 & 0 & 2 & 2 & 2 & 19 & 12 & 11 & 11 & 11 & 9\\
Prefix + Target & 10 & 19 & 16 & 4 & 5 & 5 & 2 & 5 & 4 & 4 & 20 & 12 & 11 & 11 & 11 & 9\\
Instructed & 8 & 13 & 20 & 6 & 8 & 8 & 5 & 10 & 8 & 8 & 8 & 4 & 4 & 8 & 4 & 4\\
Instructed + Target & 11 & 18 & 23 & 8 & 11 & 11 & 7 & 13 & 10 & 10 & 10 & 4 & 5 & 8 & 5 & 4\\
Local & 33 & 18 & 15 & 10 & 12 & 14 & 3 & 13 & 10 & 12 & \best{54} & \best{28} & \best{28} & \best{24} & \best{25} & \best{24}\\
Local + Target & \best{55} & \best{38} & \best{33} & \best{26} & \best{31} & \best{32} & \best{10} & \best{28} & \best{27} & \best{27} & \best{54} & \best{28} & \best{28} & \best{24} & \best{25} & \best{24}\\
\midrule
Given states & 64 & 43 & 39 & 33 & 39 & 39 & 11 & 35 & 35 & 34 & 64 & 39 & 39 & 35 & 35 & 34\\
\midrule
\end{tabular*}
\begin{tabular*}{\textwidth}{@{\extracolsep{\fill}}lrrrr@{}}
Paired difference (points) & 8B, same & 8B, different & 32B, same & 32B, different\\
\midrule
Local $-$ Instructed, CFG & $15.6\ [5.5,26.6]$ & $13.3\ [4.7,23.4]$ & $18.8\ [6.3,32.8]$ & $15.6\ [4.7,28.1]$\\
Local $-$ Instructed, State & $16.4\ [6.3,28.1]$ & $13.3\ [3.9,24.2]$ & $18.0\ [7.0,30.5]$ & $15.6\ [5.5,26.6]$\\
State $-$ CFG, Local & $0.8\ [-3.1,4.7]$ & $0.0\ [-3.1,3.9]$ & $0.0\ [-4.7,4.7]$ & $-0.8\ [-4.7,3.9]$\\
\bottomrule
\end{tabular*}
\caption{Paired stories. \emph{Txt} counts pairs with all states correct (64). An 8B judge checks pose and state (128 groups per seed protocol). Under \emph{State}, \emph{Do} and \emph{Skip} test compliant and ignored endings separately; \emph{Req} requires both. \emph{Exp}, \emph{CFG} and \emph{State} compare explicit, classifier-free and state guidance on both reversals; \emph{Ref} adds portrait retrieval. Bold marks the best result excluding given states. Paired differences hold Target fixed (95\% object-bootstrap intervals).}
\label{tab:branch}
\end{table*}

\subsection{Measuring action changes across pages}
\label{sec:diagnosis}
Story benchmarks test alignment with the script \citep{vinabench,vistorybench}. The palace and street alone could identify the nightingale's pages. To test verb sensitivity \citep{verbsaction,verbclip}, we swap \emph{sing} ($\alpha$) and \emph{fly} ($\beta$) across frames \citep{valse,velo}. For unit image and sentence vectors $y_i,t_{i\alpha}$ and $\Delta y=y_1-y_2$, the margins are
\begin{align}
 s&=(t_{1\alpha}-t_{2\beta})^\top\Delta y,\label{eq:trade}\\
 s'&=(t_{1\beta}-t_{2\alpha})^\top\Delta y,\notag\\
 v&=\tfrac12(s-s')=q^\top\Delta y,\label{eq:evidence}\\
 q&=\tfrac12\sum_{i=1}^2(t_{i\alpha}-t_{i\beta}).\notag
\end{align}
On StorySalon \citep{storysalon}, CLIP and SigLIP2 \citep{clip,siglip2} usually prefer the scripted verbs ($v>0$), yet swaps rarely pass Each (Appendix~\ref{app:checks}).

\section{Theoretical Analysis}
\label{sec:theory}
We therefore analyze overall page matching and per-page evidence separately. \emph{Assign} asks whether the intended image--sentence pairing outscores the swap \citep{ttm}. \emph{Each} adapts Winoground's text score \citep{thrush2022winoground} and asks whether each image favors its own verb. Positive $s_i=q^\top y_i$ favors singing. For $g=(s_1-s_2)/2$ and $b=(s_1+s_2)/2$, the tests reduce to
\begin{equation}
 \textit{Assign}\iff g>0,\qquad \textit{Each}\iff g>|b|.
 \label{eq:two}
\end{equation}
If $0>s_1>s_2$, both pictures favor flying. Assign still passes by elimination \citep[Appendix~J]{hide}: the swapped pairing is worse, and the shared preference $b$ cancels in the margin \citep{paircycles}. Each, in contrast, requires $s_1>0>s_2$.

Proposition~\ref{prop:sphere} makes this gap precise.
\begin{proposition}
\label{prop:sphere}
Fix the image Gram matrix, all similarities to the original sentences and all assignment margins for arbitrary lists of unit text probes. Let $P_\perp$ project onto the orthogonal complement of the span of the original sentences and image differences. For mean image vector $\mu$, set $z=P_\perp\mu$. The admissible embeddings are exactly those of the form
\begin{equation}
 y_i'=y_i-z+w,\quad P_\perp w=w,\quad \|w\|=\|z\|.
 \label{eq:bookshift}
\end{equation}
\end{proposition}

The shift changes $b$ at fixed $g$; one common shift per StorySalon book makes every pair fail Each (Appendix~\ref{app:shift}). Page matching can thus remain perfect while every per-page comparison fails.

\section{Experiments}
\label{sec:experiments}
We evaluate state tracking in paired narratives and natural stories, action illustration in complete books, and event effects across changes of pose.

\subsection{Persistence and convergence}
\label{sec:branches}
To test whether a text reader preserves states that should persist and changes those that should not, we construct 64 pairs of three-page stories about 16 objects. Each pair begins in opposite states, expressed through paraphrases, unrealized plans, flashbacks or competing referents. After a distraction, the character ignores a request or complies with it (Figure~\ref{fig:leader}). We balance the requested state and fix the final pose. Two control endings reverse the initial state, one naming the object and one using \emph{it}.

\paragraph{Reading the story.} Qwen3-VL-Instruct \citep{qv} reads each story separately. Starting from the same opening prediction, \emph{Prefix} rereads the story so far, \emph{Instructed} adds rules for completed events and distractions, and \emph{Local} updates only the last predicted state. Any text reader can be paired with \emph{Target}, which skips irrelevant events. We average predictions over both answer orders.

\paragraph{Drawing the pages.} FLUX.2 Klein 4B \citep{klein} receives a portrait and a prompt specifying the pose and predicted state. \emph{Explicit} uses this prompt alone; \emph{CFG} (classifier-free guidance) \citep{cfg} replaces $c_s$ in Eq.~\ref{eq:cross} with empty text; \emph{State} applies Eq.~\ref{eq:cross}. We draw each input once per seed, so readers predicting the same state select the same picture. An 8B judge sees one picture at a time and checks the pose and state, allowing \emph{unclear}. Rendering settings are in Appendix~\ref{app:comparisons}.

\begin{table}[!ht]
\centering\footnotesize
\setlength{\tabcolsep}{1pt}
\begin{tabular*}{\columnwidth}{@{\extracolsep{\fill}}lrrrrrrrr@{}}
\toprule
& \multicolumn{4}{c}{8B} & \multicolumn{4}{c}{32B}\\
\cmidrule(lr){2-5}\cmidrule(lr){6-9}
Reader & Chg & Hold & All & Bal & Chg & Hold & All & Bal\\
\midrule
Carry & 0 & \best{782} & 782 & 46.9 & 0 & \best{809} & 809 & 48.6\\
Prefix & 36 & 727 & 763 & 68.3 & 40 & 787 & \best{827} & 74.6\\
Local & \best{51} & 632 & 683 & \best{72.9} & \best{44} & 753 & 797 & 75.3\\
+ Target & 49 & 634 & 683 & 71.6 & \best{44} & 754 & 798 & \best{75.4}\\
+ Property & 35 & 760 & \best{795} & 69.6 & --- & --- & --- & ---\\
\midrule
\end{tabular*}
\begin{tabular*}{\columnwidth}{@{\extracolsep{\fill}}lrr@{}}
8B check & Skip hold & Skip change\\
\midrule
Target & 21/1483 & \best{2}/74\\
Property & \best{1290}/1483 & 31/74\\
\bottomrule
\end{tabular*}
\caption{TRIP. Chg and Hold count correct trajectories among 73 changing and 833 stable ones; All is their sum and Bal their average rate (\%). Lower rows count skipped successive updates; higher Skip hold and lower Skip change are better. Bold marks the best per column.}
\label{tab:real}
\end{table}

\begin{table*}[t]
\centering\footnotesize
\begin{tabular*}{\textwidth}{@{\extracolsep{\fill}}lrrrrrr@{}}
\toprule
Method & Draws & Assign & Each & Next & Full & All\\
\midrule
Plain prompt & 1 & 77.5 & 34.6 & 28.0 & 22.6 & 12.2\\
StyleAligned & 1 & 73.0 & 22.6 & 18.5 & 12.2 & 7.1\\
Sidecar & 1 & 77.4 & 29.1 & 25.7 & 16.8 & 7.5\\
ReDiStory & 1 & 73.8 & 29.3 & 24.0 & 17.3 & 8.1\\
AcT2I & 1 & 77.9 & 29.8 & 24.0 & 18.1 & 10.4\\
\midrule
Story-Iter (1) & 2 & 76.6 & 31.9 & 26.5 & 19.9 & 12.1\\
Story-Iter (10) & 11 & 79.3 & 25.7 & 20.2 & 14.3 & 8.6\\
ELECT & 2 & 70.1 & 16.8 & 14.8 & 9.0 & 6.2\\
\midrule
Pooled drafts & 2 & 74.9 & 28.0 & 21.9 & 15.6 & 11.1\\
AB-SVR (adapted) & 2 & 77.1 & 26.8 & 21.3 & 14.4 & 9.7\\
NAG & 2 & 84.5 & 36.6 & 29.9 & 22.4 & 13.8\\
\midrule
\method{}, Uniform & 2 & 89.1 & 49.4 & 46.2 & 28.0 & 15.7\\
\method{}, Split & 2 & 85.2 & 43.6 & 40.8 & 27.7 & 16.4\\
\method{}, Cast & 2 & 83.5 & 43.0 & 40.0 & 25.7 & 15.2\\
\method{}, Adaptive & 2 & 83.4 & 43.7 & 42.4 & 26.6 & 16.0\\
\midrule
Action cues & 1 & 84.4 & 37.1 & 31.0 & 24.4 & 12.8\\
Adaptive with cues & 2 & \best{89.7} & \best{51.4} & \best{47.3} & \best{33.4} & \best{23.5}\\
\bottomrule
\end{tabular*}
\caption{Story50, first seed. Draws include drafts. Assign matches verbs, Each tests both pages, Next tests successive appearances, Full tests sentences, and All adds crop discrimination to Each and Full. Rates are book means (\%). The last two rows add action descriptions. Bold marks the best result per column. Alignment and appearance metrics appear in Appendix~\ref{app:transfer}.}
\label{tab:story}
\end{table*}

\paragraph{Testing convergence.} A shared seed lets one drawing satisfy both stories after compliance. For each pair, we test both shared assignments of the two states, $(a,a)$ and $(b,b)$, and both distinct assignments, $(a,b)$ and $(b,a)$; each assignment defines one group.

With Target, Local outperforms Instructed on the request endings and when both reversal controls are included (Table~\ref{tab:branch}). With Local fixed, State and CFG perform similarly, so the gain comes from local state updates rather than generation guidance.

\paragraph{Case study.} Figure~\ref{fig:leader} shows what this mechanism must handle. The two stories start with the book open and closed, and a friend later asks the man to open it after an irrelevant laptop event. Prefix and Instructed treat the laptop as a state-changing event and predict that the closed book is now open. Local tracks the book through the earlier pages, and pairing it with Target removes the distraction, preserving the initial difference so that the request yields the correct ending in both stories. The contrast is visible in the figure: the open-book pair shares an ending, while the closed-book pair diverges depending on compliance.

\begin{table*}[t]
\centering\footnotesize
\setlength{\tabcolsep}{2.1pt}
\begin{tabular*}{\textwidth}{@{\extracolsep{\fill}}llrrrrrr@{\hspace{16pt}}rrrrrr@{}}
\toprule
 & & \multicolumn{6}{c}{Story50} & \multicolumn{6}{c}{Story100, held out}\\
\cmidrule(lr){3-8}\cmidrule(lr){9-14}
Method & Guide & Each & Next & Full & Act & ID & A+I & Each & Next & Full & Act & ID & A+I\\
\midrule
Draft & --- & 34.6 & 28.0 & 22.6 & 13.1 & 67.8 & 7.2 & 34.8 & 27.5 & 20.3 & 14.2 & 70.0 & 9.2\\
NAG & Pooled & 36.6 & 29.9 & 22.4 & 19.3 & 72.4 & 14.5 & 35.3 & 33.2 & 21.5 & 16.7 & 70.5 & 11.0\\
Guide only & Revised & 33.4 & 26.1 & 20.0 & 17.6 & \best{74.0} & \best{15.4} & 34.1 & 29.5 & 19.9 & 14.6 & 71.1 & 10.4\\
\midrule
All rivals & Pooled & 42.0 & 36.5 & 26.8 & 17.8 & 66.6 & 12.1 & 40.3 & 36.4 & 25.0 & 21.0 & 67.5 & 11.9\\
Uniform & Revised & \best{49.4} & 46.2 & \best{28.2} & 27.6 & 64.3 & 12.3 & 42.4 & 41.4 & 26.7 & 21.3 & 66.2 & 12.2\\
Neighbors & Pooled & 40.3 & 40.0 & 25.5 & 18.2 & 61.7 & 13.1 & 41.0 & 42.4 & 24.8 & 25.2 & 65.2 & \best{18.3}\\
Neighbors & Revised & 47.4 & \best{48.1} & 27.4 & \best{28.1} & 62.9 & 11.7 & \best{42.9} & \best{45.5} & 26.8 & 23.4 & 63.3 & 15.0\\
Heads only & Pooled & 41.4 & 37.5 & 25.2 & 19.5 & 71.5 & 15.2 & 40.6 & 36.4 & 25.4 & \best{25.3} & 68.2 & 15.5\\
Split & Revised & 43.6 & 40.8 & 27.7 & 19.8 & 72.6 & 11.9 & 42.2 & 41.9 & \best{27.1} & 24.0 & \best{74.6} & 17.0\\
\bottomrule
\end{tabular*}
\caption{Effect of changing only the visual guide (first seed, \%). Below the rule, paired rows share a prompt. Each and Full use all pairs. Next uses 258 and 215 successive pairs. On the 166 Story50 and 215 held-out pairs with foils, Qwen3-VL-8B tests actions (Act), identity (ID) and their conjunction (A+I). Bold marks the best result per column.}
\label{tab:role}
\end{table*}

\paragraph{Natural stories.} On TRIP \citep{trip}, \emph{Carry} repeats the opening prediction, and Local detects more state changes than Prefix (Table~\ref{tab:real}). A sentence can concern an object without affecting the property at issue: using a shower need not change whether it works. A property-aware check suppresses such false updates and gives the highest overall accuracy at 8B, while Local retains its advantage in detecting real changes. Specifying the predicted open or closed state improves scores from both judges (Appendix~\ref{app:history}).

\subsection{Illustrating complete stories}
\label{sec:books}
We evaluate both released Story-Iter collections \citep{storyiter} and report full-book results on Story50 and Story100, including the held-out books of Story100. Split is developed on Story50; the Story100 development, validation and held-out splits are disjoint.

\paragraph{Setup.} We fix the drafts and redraw with SDXL-Turbo \citep{sdxl,add}. We also test \emph{Cast}, which retrieves the first page with the same cast, and \emph{Adaptive}, which fits page-specific margins (Appendix~\ref{app:assignment}); rendering settings are in Appendix~\ref{app:comparisons}.

\paragraph{Measures.} We score sentence alignment with CLIP-T. For each character, Grounding DINO crops \citep{gdet} are compared with the first appearance by CLIP similarity (aCCS) and Inception distance (aFID) \citep{fid,theater}; \emph{Miss} counts undetected mentions, and lower aFID and Miss are better (Appendix~\ref{app:measures}).

An independent parser identifies Story50 pairs with a shared character and different verbs. We average scores by book and obtain paired 95\% intervals by resampling books (Appendix~\ref{app:measures}).

Assign and Each require detections and positive margins from both CLIP and SigLIP2. \emph{Next} applies Each to successive appearances, including across intervening pages. \emph{Full} requires both pictures to favor their sentences over all verb and frame swaps. For pairs passing Each and Full, \emph{All} scores the fraction of other characters that both CLIP and DINOv2 \citep{dino2} rank below the matching crop. Other pairs score zero.

\paragraph{Comparisons.} Visual baselines share features \citep{style}, drafts (Story-Iter) or a portrait (ELECT). Text baselines reuse descriptions \citep{sidecar}, decorrelate frame embeddings \citep{redistory} or expand actions \citep{act2i}. Adapted AB-SVR \citep{tailor} and NAG \citep{nag} use our pooled references $R$ (Appendix~\ref{app:comparisons}).

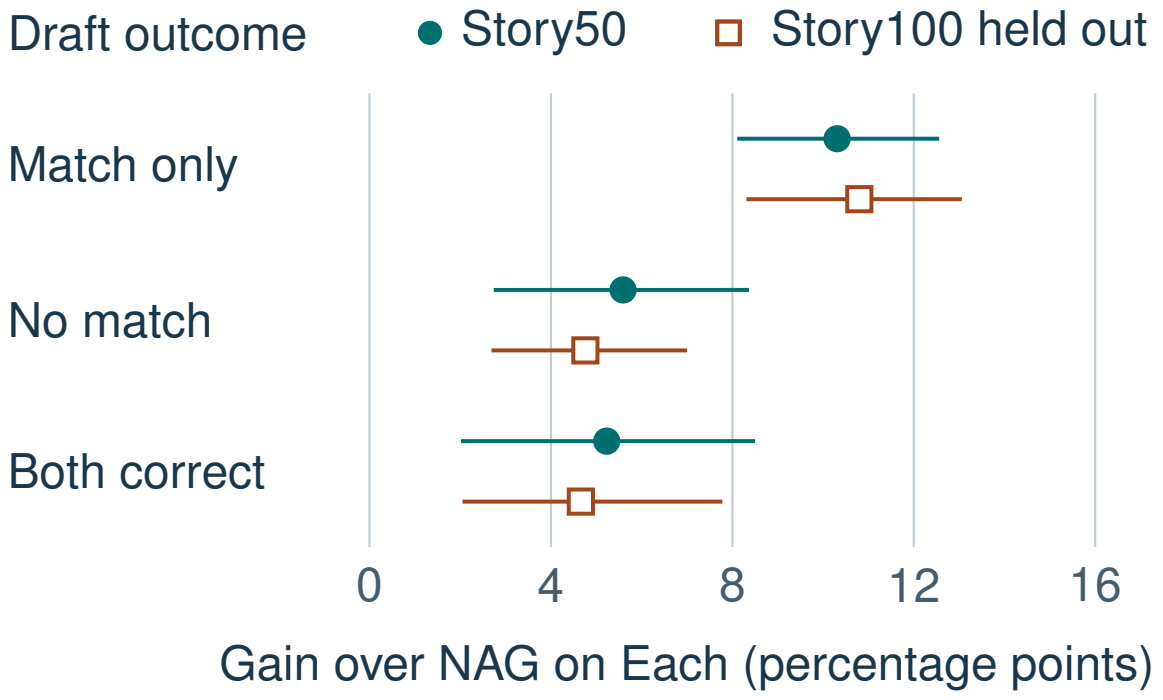
\begin{figure}[t]
\centering
\begin{tikzpicture}[x=1mm,y=1mm,every node/.style={font=\sffamily\footnotesize,inner sep=0pt,text=ink}]
\node[anchor=west] at (0,42) {Draft outcome};
\fill[sing] (28,42) circle (.8);
\node[anchor=west] at (30,42) {Story50};
\draw[fly,thick] (47,41.25) rectangle (48.5,42.75);
\node[anchor=west] at (50.5,42) {Story100 held out};
\foreach \v in {0,4,8,12,16}{
 \draw[rulegrey] (24+3*\v,8)--(24+3*\v,38);
 \node[text=muted] at (24+3*\v,5.5) {\v};
}
\foreach \name/\y in {Match only/33,No match/23,Both correct/13}{\node[anchor=west] at (0,\y) {\name};}
\foreach \y/\l/\m/\h in {35/8.11/10.31/12.56,25/2.74/5.59/8.37,15/2.02/5.23/8.50}{
 \draw[sing,line width=.75pt] (24+3*\l,\y)--(24+3*\h,\y);
 \fill[sing] (24+3*\m,\y) circle (.9);
}
\foreach \y/\l/\m/\h in {31/8.31/10.80/13.06,21/2.69/4.76/7.00,11/2.05/4.66/7.78}{
 \draw[fly,line width=.75pt] (24+3*\l,\y)--(24+3*\h,\y);
 \draw[fly,fill=white,line width=.75pt] (23.2+3*\m,\y-.8) rectangle (24.8+3*\m,\y+.8);
}
\node at (45,0) {Gain over NAG on Each (percentage points)};
\end{tikzpicture}
\caption{Uniform's gain over NAG on Each, by draft outcome. \emph{Match only}: passes Assign but fails Each; \emph{No match}: fails Assign; \emph{Both correct}: passes Assign and Each. We keep pairs detected in both seeds. Points give estimates and lines give paired 95\% intervals.}
\label{fig:flow}
\end{figure}

\begin{table*}[t]
\centering\footnotesize
\setlength{\tabcolsep}{1.1pt}
\begin{minipage}[t]{.485\textwidth}
\begin{tabular*}{\linewidth}[t]{@{\extracolsep{\fill}}lrrrr@{\hspace{5pt}}rrrr@{}}
\toprule
Turbo & \multicolumn{4}{c}{Original} & \multicolumn{4}{c}{Transfer}\\
\cmidrule(lr){2-5}\cmidrule(lr){6-9}
 & Pose & State & Joint & Check & Pose & State & Joint & Check\\
\midrule
Explicit & 37 & 11 & 6 & 3 & 62 & 18 & 8 & 2\\
State & 32 & 21 & 9 & 7 & 50 & 46 & 14 & 6\\
Double & 32 & \best{50} & \best{14} & \best{11} & 37 & \best{62} & 17 & 10\\
Pose only & \best{69} & 12 & 9 & 4 & \best{111} & 16 & 14 & 2\\
Text only & 57 & 24 & 11 & 7 & 93 & 36 & 24 & \best{12}\\
Dual & 67 & 28 & \best{14} & 9 & 104 & 46 & \best{37} & \best{12}\\
\bottomrule
\end{tabular*}
\end{minipage}\hfill\begin{minipage}[t]{.485\textwidth}
\begin{tabular*}{\linewidth}[t]{@{\extracolsep{\fill}}lrrrr@{\hspace{5pt}}rrrr@{}}
\toprule
Klein & \multicolumn{4}{c}{Original} & \multicolumn{4}{c}{Transfer}\\
\cmidrule(lr){2-5}\cmidrule(lr){6-9}
 & Pose & State & Joint & Check & Pose & State & Joint & Check\\
\midrule
History & \best{124} & 10 & 10 & 5 & 105 & 14 & 13 & 0\\
Rule & 117 & 10 & 9 & 4 & \best{106} & 9 & 9 & 0\\
Explicit & 120 & 65 & 62 & 63 & 104 & 61 & 44 & 30\\
State & 121 & 71 & 69 & \best{73} & 101 & \best{70} & 56 & \best{37}\\
Double & 116 & \best{76} & \best{71} & 72 & 99 & 69 & 53 & 36\\
Dual & 120 & 69 & 68 & 71 & 102 & 68 & \best{57} & 35\\
\bottomrule
\end{tabular*}
\end{minipage}
\caption{Reversed histories (128 pairs). Joint requires both poses and states. Check also accepts the true state and rejects its opposite. Pose only omits state contrast; Text only omits visual contrast. Bold marks the best result per column.}
\label{tab:history}
\end{table*}

\subsection{Effects of revising the visual reference}
\label{sec:following}
Uniform improves Each, Next and Full over both visual and text baselines without action cues (Table~\ref{tab:story}). For each book and measure, we compare against the best of NAG and Story-Iter, adding ELECT and AB-SVR on Story50. Uniform also wins or ties on Next in every held-out book after averaging seeds. Standard alignment and appearance metrics (Appendix~\ref{app:transfer}) favor plain or style-focused baselines: CPVC deliberately moves the visual guide away from a literal page representation toward action separation, while style and portrait baselines are optimized for appearance. The tradeoff is clearest in identity checks, where Split recovers much of that advantage (Table~\ref{tab:gains}).

Uniform helps most when drafts match by elimination (Figure~\ref{fig:flow}). Most corrected pairs still pass Each with the original shared preference $b$, so increasing the gap between pages suffices for these pairs (Appendix~\ref{app:independent}).

\paragraph{Contrast scope.}
\label{sec:source}
Revising the visual guide improves Next whether we contrast all actions, only neighboring actions or just verb heads (Tables~\ref{tab:role} and~\ref{tab:gains}). Nearby actions also outperform verbs from other books on held-out Next (Appendix~\ref{app:ablations}).

Adaptive is strongest on Each with LCM-SDXL and improves Each over action baselines on Story50 (Table~\ref{tab:story}; Appendix~\ref{app:transfer}).

\subsection{Action and character identity}
\label{sec:reader}
On EvalMuse \citep{evalmuse}, direct questions to an 8B judge distinguish actions better than CLIP or SigLIP2, which rank near chance across labels (Appendix~\ref{app:checks}). The judge identifies both actions (Act) and distinguishes the character from a foil (ID); A+I requires both, with ties counted as errors.

Pairs that pass Next are also more likely to pass A+I. The two goals can trade off: revising the guide for Neighbors raises Next but slightly reduces A+I because the updated guide favors action separation over appearance. Split addresses this by changing only the prompt; at matched rival occurrences and weights, it improves identity and approaches strong pooled baselines on held-out A+I (Table~\ref{tab:gains}).

\begin{table}[!t]
\centering\footnotesize
\setlength{\tabcolsep}{1pt}
\begin{tabular*}{\columnwidth}{@{\extracolsep{\fill}}lrr@{}}
\toprule
Contrast & Story50 & Held out\\
\midrule
\multicolumn{3}{@{}l}{\emph{Uniform minus best per book, first seed}}\\

Next & \best{$12.8\ [5.5,23.8]$} & \best{$6.6\ [3.9,9.3]$}\\

All & $0.8\ [-2.6,4.0]$ & \best{$2.3\ [0.9,3.9]$}\\
\midrule
\multicolumn{3}{@{}l}{\emph{Uniform minus NAG, two seeds}}\\
Next & \best{$12.1\ [7.7,17.4]$} & \best{$11.9\ [8.0,15.8]$}\\

\midrule
\multicolumn{3}{@{}l}{\emph{Next at fixed prompt, two seeds}}\\
All rivals & \best{$7.0\ [2.7,12.7]$} & \best{$4.9\ [1.3,8.9]$}\\
\multicolumn{3}{@{}l}{\emph{First seed, fixed prompt}}\\
Neighbors & \best{$8.2\ [1.1,19.2]$} & \best{$3.1\ [1.4,5.1]$}\\
Heads only & \best{$3.4\ [0.9,5.9]$} & \best{$5.6\ [1.6,10.1]$}\\
\midrule
\multicolumn{3}{@{}l}{\emph{Split minus comparator, first seed}}\\
ID, matched & \best{$4.8\ [1.2,9.0]$} & \best{$12.5\ [2.3,25.1]$}\\
A+I, Draft & \best{$4.7\ [1.4,8.5]$} & \best{$7.9\ [3.4,12.4]$}\\
A+I, Uniform & $-0.4\ [-4.4,3.1]$ & \best{$4.9\ [0.9,10.0]$}\\
A+I, Neighbors & $-1.1\ [-3.5,0.8]$ & $-1.3\ [-4.6,1.8]$\\
\midrule
\multicolumn{3}{@{}l}{\emph{Next pass minus fail, Uniform redraw}}\\
Act & \best{$19.7\ [8.4,32.7]$} & \best{$21.6\ [10.2,33.6]$}\\
A+I & \best{$12.5\ [3.8,22.4]$} & \best{$12.6\ [3.7,22.9]$}\\
\bottomrule
\end{tabular*}
\caption{Differences in points (95\% intervals); bold marks intervals above zero. Neighbors uses pooled guides. Matched compares Split with Uniform at fixed rival occurrences and weights (103 pairs per set). The last block compares pairs within books with both outcomes (11 and 12 books, fixed draft foil).}
\label{tab:gains}
\end{table}

\subsection{Object states across changes of pose}
\label{sec:past}
We reverse two events before a distraction and a common final sentence, as in \emph{open, then close} versus \emph{close, then open}. \emph{Original} keeps the objects and actors; \emph{Transfer} replaces them and their poses with held-out ones.

\paragraph{Baselines.} \emph{History} conditions on earlier images, \emph{Rule} adds tracking instructions, and \emph{Explicit} names the resulting state. \emph{State} applies Eq.~\ref{eq:cross}; \emph{Double} doubles it; \emph{Pose only} and \emph{Text only} omit state and visual contrast; \emph{Dual} combines both.

Klein often gets the pose right but repeats the same state across histories. Naming the state yields the largest gain in Joint, and adding pose guidance to State helps more on Turbo than on Klein (Tables~\ref{tab:history} and~\ref{tab:reread}).

\paragraph{Guidance strength.} Doubling the state correction improves state and joint accuracy on Turbo and gives smaller gains on Klein (Table~\ref{tab:history}), suggesting that stronger guidance helps most when the renderer tends to reuse the previous state.

\paragraph{Human judgments.} In a blind comparison of Klein pairs (Table~\ref{tab:human}), both raters judged more states correct with Dual than with Rule. Dual combines an explicit description with pose and state guidance.

\paragraph{Using the previous picture.} With a previous page as reference, pairing an opposite-state prompt with the earlier pose reduces repetition of the old pose and improves Joint for both judges (Appendix~\ref{app:branches}). With Local and Target predicting the state, the earlier pose also improves Path; the reference thus carries useful context even when the state is inferred rather than given.

\begin{table}[!ht]
\centering\footnotesize
\setlength{\tabcolsep}{1.5pt}
\begin{tabular*}{\columnwidth}{@{\extracolsep{\fill}}lrrrrrr@{}}
\toprule
& \multicolumn{2}{c}{State}&\multicolumn{2}{c}{Pose}&\multicolumn{2}{c}{Joint}\\
\cmidrule(lr){2-3}\cmidrule(lr){4-5}\cmidrule(lr){6-7}
& Rule & Dual & Rule & Dual & Rule & Dual\\
\midrule
Original & 2 & \best{19} & \best{32} & \best{32} & 2 & \best{19}\\
Transfer & 1 & \best{17} & 19 & \best{23} & 1 & \best{10}\\
\bottomrule
\end{tabular*}
\caption{Passes in 32 judgments per set (16 cases $\times$ two raters). Bold marks the better result per column.}
\label{tab:human}
\end{table}

\section{Conclusion}
We presented a framework for story visualization that tracks object states through relevant events and contrasts actions across pages. A reader updates an object's state only when an event concerns it; state guidance contrasts the predicted state with its opposite, and cross-page verb contrasts revise the visual reference and prompt. Across paired stories, natural stories, and complete books, these components improve state tracking and page--action matching, and reveal how global matching can conceal missing actions. Faithful story illustration thus depends as much on tracking what persists as on preserving appearance. Future work will extend the framework to open-ended properties and interactive illustration workflows.

\clearpage
\section*{Limitations}
Our experiments focus on English narratives and binary object states, with the target object, candidate states and event boundaries supplied as inputs. The evaluation relies mainly on automatic judges, supplemented by a focused human comparison. Extending the approach to open-ended properties, other languages and interactive illustration workflows is a natural direction for future work.

\section*{Ethical Considerations}
This work uses publicly available narrative datasets and model-generated images. Its only human study involved two adult volunteers who participated voluntarily and gave informed consent; no personal or sensitive data were collected. Because generative story illustrations can reproduce social biases or be mistaken for factual depictions, and automatic judges can inherit similar biases, we position this work as a research prototype rather than a deployment-ready tool.

\section*{Acknowledgments}
LLM was used for language polishing. All AI-assisted parts were reviewed and verified by the authors, who take full responsibility for the content of this paper.

\bibliography{references}
\clearpage
\appendix
\section{From Assignment to Individual Pages}
\label{app:proof}

Structured prediction imposes margins between assignments \citep{taskar,large}. Optimal transport can align images and text \citep{otclip} or infer pseudo-labels \citep{iota}. Here the script gives the assignment.

\subsection{Fixed assignment margins}
\label{app:shift}
For unit probes $(u_i)$, compare $\sum_i y_i^\top u_{\pi(i)}$ across permutations $\pi$. Exchanging $u,-u$ on pages $i,j$ cancels all other terms in the difference. To preserve this margin we need
\begin{equation}
 2u^\top(y'_i-y'_j)=2u^\top(y_i-y_j).
\end{equation}
Taking $u$ along each axis gives $y'_i-y_i=y'_j-y_j=\delta$ for all $i,j$. Conversely, a common shift adds $\delta^\top\sum_i u_i$ to every score sum and preserves every margin.

With sentence vectors as rows of $T_0$, preserving their scores requires $T_0\delta=0$. A fixed image Gram matrix requires
\begin{equation}
 \delta^\top(y_i+y_j)+\|\delta\|^2=0\quad\text{for all }i,j.
\end{equation}
Subtracting the diagonal equations gives $\delta^\top(y_i-y_j)=0$. Thus $P_\perp\delta=\delta$ and $\delta^\top y_i=\delta^\top\mu=\delta^\top z$, so all Gram constraints reduce to
\begin{equation}
 2\delta^\top z+\|\delta\|^2=0
 \iff \|z+\delta\|^2=\|z\|^2.
\end{equation}
Hence $w=z+\delta$ satisfies Eq.~\ref{eq:bookshift}. Conversely, any such $w$ gives a feasible $\delta=w-z$, proving Proposition~\ref{prop:sphere}.

Both $s_i$ shift by $q^\top(w-z)$, leaving $g$ fixed. With $q_\perp=P_\perp q$ and $r=\|z\|$, we have $b'=b-q^\top z+q_\perp^\top w$. Cauchy--Schwarz gives $|q_\perp^\top w|\le r\|q_\perp\|$. For $q_\perp\ne0$, the extremes occur at $w=\pm rq_\perp/\|q_\perp\|$. Otherwise $b'$ is fixed. By Eq.~\ref{eq:two}, Each holds throughout this sphere in embedding space exactly when
\begin{equation}
 g>|b-q^\top z|+\|z\|\|P_\perp q\|.
 \label{eq:all}
\end{equation}

\paragraph{One shift per book.} With CLIP alone, 472 of 1,284 StorySalon pairs pass Each at tolerance $10^{-7}$. Starting at $w=z$, we take the largest positive $(g-|b'|)/\|q_\perp\|$ over nonzero $q_\perp$. Along the axis $q_\perp/\|q_\perp\|$, we move $10^{-4}$ past the nearer boundary $|b'|=g$, rescale the orthogonal component to keep $\|w\|=r$ and retest all pairs, allowing random restarts. One shift in each of 165 books (median length $0.037$) eliminates all passes. Original similarities change by less than $10^{-12}$.

To isolate one pair, we append the remaining contrasts $q_j^\top$ to $T_0$, fixing their scores via $q_j^\top\delta=0$. In books with multiple comparisons, this construction reverses a sign for 368 of 434 passing pairs individually.

\subsection{Uniform revision}
For $n$ pages, set $A_0=A-\mathbf1\bar p^\top$ and $J_0=\kappa A_0$. Since row permutations preserve both the row sum and the Frobenius norm,
\begin{align}
\ip{J_0}{A-\pi A}
 &=\kappa(\|A\|_F^2-\ip{A}{\pi A})\notag\\
 &=\tfrac{\kappa}2\|A-\pi A\|_F^2.
\end{align}
Thus $J_0$ meets Eq.~\ref{eq:uniform} with equality. For uniform $\pi$, $\mathbb E[\pi A]=\mathbf1\bar p^\top$ even with repeats. For feasible $J$, averaging $\ip{J-J_0}{A-\pi A}\ge0$ gives $\ip{J-J_0}{A_0}\ge0$. Expanding around $J_0$ yields
\begin{align}
 \|J\|_F^2-\|J_0\|_F^2
 &=\|J-J_0\|_F^2+2\kappa\ip{J-J_0}{A_0}\notag\\
 &\ge\|J-J_0\|_F^2.
\end{align}
Hence $J_0$ is the unique minimizer. For actions $a,b$ on pages $i,j$, the mean cancels in $u_i-u_j=r_i-r_j+\kappa q_G$. The score gap along $q_G$ grows by $\kappa\|q_G\|^2$ even if both guides favor one action.

\subsection{From permutations to action counts}
\label{app:assignment}
\paragraph{Adaptive revision.} Give each action an offset $t_a$. Stack the $m\ge2$ distinct action vectors in $P$ and subtract their mean to form $B$. For page $i$ and rival $b$, let $q_{ib}=p_{a_i}-p_b$ and $m_{a_i b}=\tfrac\kappa2\|q_{ib}\|^2$. With $(FX)_i=x_{i+1}-x_i$, we solve
\begin{align}
\min_{X,t}\quad &\tfrac12\|X-R\|_F^2+\tfrac{1}{2\beta}\|t\|^2 \notag\\
 &+\tfrac{\tau}{2}\|F(X-\kappa A)\|_F^2\label{eq:problem}\\
\text{s.t.}\quad &x_i^\top q_{ib}-t_{a_i}+t_b\ge m_{a_i b},\notag\\
 &\textstyle\sum_i x_i=\sum_i r_i.\notag
\end{align}
The last penalty encourages successive guides to differ by $\kappa(p_{a_{i+1}}-p_{a_i})$. We set $\tau=0.5$ and $\beta=0.1\|B\|_F^2/m$. To encode the offsets, we apply a common shift (Appendix~\ref{app:translate}),
\begin{equation}
 u_i=x_i+d,\qquad d=-B^+(t-\bar t\mathbf1),
 \label{eq:translate}
\end{equation}
where $\bar t$ is the mean offset over distinct actions.

These assignment potentials \citep{kuhn} cancel since any permutation $b_i=a_{\pi(i)}$ preserves counts. Thus $\sum_i t_{b_i}=\sum_i t_{a_i}$ and
\begin{equation}
 \sum_i x_i^\top q_{ib_i}\ge\sum_i (m_{a_i b_i}+t_{a_i}-t_{b_i})=\sum_i m_{a_i b_i}.
\end{equation}

\paragraph{Existence.} For $\gamma>\kappa$, set $z=\bar r-\gamma\bar p$, $x_i=z+\gamma p_{a_i}$ and $t_a=z^\top p_a+\gamma\|p_a\|^2/2$. Then $\bar x=\bar r$. The terms in $z$ cancel, giving
\begin{align}
 &x_i^\top q_{ib}-t_{a_i}+t_b\notag\\
 &=\gamma p_{a_i}^\top q_{ib}-\tfrac\gamma2(\|p_{a_i}\|^2-\|p_b\|^2)\notag\\
 &=\tfrac\gamma2\|q_{ib}\|^2>m_{a_i b}.
\end{align}
For $\beta>0$ and $\tau\ge0$, the coercive, strictly convex objective has a unique minimizer on this closed convex set. Strict feasibility implies strong duality by Slater's condition.

\subsection{Solving for the guides and offsets}
\label{app:dual}
Let $J=\tau F^\top F$, $K=(I+J)^{-1}$ and $C=I-\mathbf1\mathbf1^\top/n$. Since $F\mathbf1=0$, the symmetric matrix $K$ fixes $\mathbf1$ and commutes with $C$. Set $R'=K(R+\kappa JA)$ and $V=X-R'$. As $R'$ shares the mean of $R$, we require $CV=V$. In Eq.~\ref{eq:problem}, $K^{-1}R'=R+\kappa JA$ cancels the linear term in $V$. Only $\tfrac12\ip{V}{K^{-1}V}$ depends on $V$.

For the comparison constraints, introduce multipliers $\lambda_{ib}\ge0$ and define
\begin{align}
 W_i&=\sum_{b\ne a_i}\lambda_{ib}(e_{a_i}-e_b)^\top,\notag\\
 h_{ib}&=m_{a_i b}-(r'_i)^\top q_{ib}.
\end{align}
With $e_a$ the $a$th basis vector, row $i$ of $WP$ sums the weighted contrasts $q_{ib}^\top$. Subtracting weighted slacks with $\ip{V}{WP}=\ip{V}{CWP}$ gives, up to a constant,
\begin{align}
 \mathcal L&=\tfrac12\ip{V}{K^{-1}V}-\ip{V}{CWP}\notag\\
 &\quad+\tfrac1{2\beta}\|t\|^2+t^\top W^\top\mathbf1+\sum_{i,b}\lambda_{ib} h_{ib}.
\end{align}
Since $K^{-1}V-CWP$ is centered and $t$ is free, setting both gradients to zero gives
\begin{equation}
 V=KCWP,\qquad t=-\beta W^\top\mathbf1.
 \label{eq:deltas}
\end{equation}
We substitute these values and minimize the negative dual over $\lambda\ge0$,
\begin{align}
 \phi(\lambda)&=\tfrac12\ip{CWP}{KCWP}\notag\\
 &\quad+\tfrac\beta2\|W^\top\mathbf1\|^2-\sum_{i,b}\lambda_{ib}h_{ib}.
\end{align}
Only $W_i$ depends on $\lambda_{ib}$, with derivative $(e_{a_i}-e_b)^\top$. By symmetry of $K$ and $CV=V$, the quadratic terms contribute $V_i q_{ib}$ and $-t_{a_i}+t_b$, giving
\begin{equation}
 \partial_{ib}\phi=x_i^\top q_{ib}-t_{a_i}+t_b-m_{a_i b}.
\end{equation}
At a minimum the slack is nonnegative and vanishes for positive multipliers.

\paragraph{Conservation.} Since $H$ projects orthogonally onto the columns of $Z$, $Z^\top(I-H)=0$ and Eq.~\ref{eq:base} gives $Z^\top R=Z^\top Y$. Each group with cast row $z^\top$ contributes $z\sum_i(x_i-r_i)^\top=0$ to $Z^\top(X-R)$. Ungrouped rows retain $R$, so $Z^\top X=Z^\top Y$. Uniform preserves these totals because $\mathbf1^\top A_0=0$. Adding $d$ can change them.

\paragraph{Event order.}\label{app:reversal} Let $S$ permute pages within fixed groups, carrying along drafts, cast rows and both axes of each sentence table. Since $SHS^\top$ projects onto the columns of $SZ$, Eq.~\ref{eq:base} gives $SR$. Each action retains its column mean and multiplicity, so $A$ and the Uniform guides follow the same permutation. The prompts follow the same order because Eq.~\ref{eq:transfer} sums over occurrences. If $S$ fixes the last page, its inputs stay unchanged even if a different event now determines an object's state. With fixed noise, exact arithmetic, order-independent tie breaking and no further order cues, the redraw is invariant.

\subsection{Realizing the offsets}
\label{app:translate}
Common shifts preserve assignment margins. We now drop the Gram and sentence constraints of Proposition~\ref{prop:sphere}. The scores $Px_i-t$ and $P(x_i+d)$ agree up to a constant exactly when $C_m(Pd+t)=0$, where $C_m=I-\mathbf1\mathbf1^\top/m$ removes the mean. With $B=C_mP$, Eq.~\ref{eq:translate} leaves the residual
\begin{equation}
 e=Bd+C_m t=(I-BB^+)C_m t.
 \label{eq:projection}
\end{equation}
As $e\perp Bv$, replacing $d$ by $d+v$ raises squared error by $\|Bv\|^2$. Equality requires $Bv=0$, hence $v\perp d$ because $d$ lies in the row space of $B$. Thus $d$ is the least squares solution of minimum norm. At rank $m-1$ the columns span the centered subspace and $e=0$.

We invert singular values above $10^{-6}$ and recompute $e=Bd+C_m t$. Differencing entries $a_i,b$ removes the means, giving
\begin{align}
 (x_i+d)^\top q_{ib}
 &=x_i^\top q_{ib}-t_{a_i}+t_b+e_{a_i}-e_b\notag\\
 &\ge m_{a_i b}-(\max_a e_a-\min_a e_a)
 \label{eq:leftover}
\end{align}
for feasible $X,t$. All Story50 groups retained rank $m-1$, with residual ranges below $3\times10^{-16}$.

\paragraph{Changing sentence frames.} For actions $a,b$ on pages $i,j$, let $q_{ij}$ average their contrast over these two frames alone and $\delta=q_{ij}-q_G$. Let $\epsilon$ bound any shortfall of $u_i^\top q_G$ and $-u_j^\top q_G$ from $m_{ab}$, including numerical error. Switching frames changes the scores by $u_i^\top\delta$ and $-u_j^\top\delta$, so
\begin{align}
 &\min\{u_i^\top q_{ij},-u_j^\top q_{ij}\}\notag\\
 &\quad\ge m_{ab}-\epsilon-\max_{k\in\{i,j\}}|u_k^\top\delta|.
 \label{eq:twoframes}
\end{align}
Before rendering, we check the premise at $\epsilon=10^{-6}$ and count pairs whose lower bound exceeds $10^{-7}$.

\subsection{Conveying a guide change in the prompt}
\label{app:local}
On page $i$, let $e_b$ be the pooled text vector for action $b$ with style instructions. Assume $e_{a_i}\ne0$. Over distinct rivals $b$, stack $q_{ib}^\top$ in $D$ and $(e_{a_i}-e_b)^\top/\|e_{a_i}\|$ in $L$. Then $M=DL^\top$ measures each prompt contrast's effect on each margin. To cover the gains $\mathbf b=[D(u_i-r_i)]_+$, we solve
\begin{align}
  w^* &\in \arg\min_{w\ge0}\mathbf1^\top w\notag\\
  \text{s.t.}\quad Mw&\ge\mathbf b.
  \label{eq:localfit}
\end{align}
When feasible, the minimum $s$ exists because nonnegative weights with bounded sum form a compact set. Otherwise let $s=\infty$.

If $w\ge0$, $\mathbf1^\top w\le1$ and $Mw\ge\alpha\mathbf b$ for $0<\alpha\le1$, then $w/\alpha$ satisfies Eq.~\ref{eq:localfit}. Thus $s\le\mathbf1^\top w/\alpha\le1/\alpha$. For finite $s$, $w=w^*/\max(1,s)$ retains the largest possible fraction $\alpha=1/\max(1,s)$, including $s=0$ when $\mathbf b=0$. Otherwise only $\alpha=0$ is possible and we use $w=0$.

At the renderer input, Eq.~\ref{eq:transfer} adds $\eta\|e_{a_i}\|L^\top w$ to the pooled target vector. For $\eta\ge0$ the resulting margins satisfy
\begin{equation}
 D(e'_i-e_{a_i})/\|e_{a_i}\|=\eta Mw\ge\eta\alpha\mathbf b.
\end{equation}

\section{Evidence for Changes of Action}
\label{app:checks}

\begin{table}[t]
\centering
\small
\begin{tabular}{@{}lrrrrr@{}}
\toprule
Reader & Intact & Swap & Omit & Verb & Flip\\
\midrule
CLIP & 85.6 & 80.2 & 83.4 & 75.0 & \best{8.9}\\
SigLIP2 & \best{89.2} & 87.0 & 88.7 & \best{80.3} & 5.0\\
\bottomrule
\end{tabular}
\caption{StorySalon book means (\%). The first three columns test the original order with verbs intact, exchanged or omitted. Verb tests $v>0$ and Flip tests $s>0>s'$ (Appendix~\ref{app:checks}).}
\label{tab:salon}
\end{table}

\paragraph{StorySalon.} We screen 7,018 pages in 515 test books for descriptions with one eligible noun--verb dependency. Pairs share a book and noun lemma and allow us to exchange distinct verbs while preserving inflection. Table~\ref{tab:salon} averages first within books and splits ties below $10^{-7}$ in absolute margin. Since $s=b_0+v$ and $s'=b_0-v$ with $b_0=(s+s')/2$, Flip requires $v>|b_0|$. Swap and Omit are controls with no preferred direction.

\paragraph{Published illustrations.}
In ViStoryBench-Lite \citep{vistorybench}, 518 pairs share a nonempty cast but differ in verb. Dropping verbs changes mean CLIP matching by under two points for GPT-4o, Gemini 3 Pro and Seedream 4.0.

\paragraph{Human narratives.} In 2,106 of 5,055 VIST test stories \citep{vist}, UDPipe \citep{udpipe} finds a recurring subject with disjoint nonempty verb sets. We match noun lemmas or pronouns without coreference resolution, excluding auxiliaries and verbs of clothing or depiction.

\paragraph{EvalMuse.} In our sample of 342 prompts \citep{evalmuse}, images with majority support for the action score 0.64 $[0.59,0.70]$ points higher on a five-point scale when other verdicts agree.

We pair prompts sharing a subject but differing in single-word verbs (97 pairs, 39 subject labels, 456 images). Within prompts, we match images whose majority verdicts differ only on the action. We compare two supported actions with one, weighting both sides equally. We average by verdict pattern, pair and subject in turn and resample subjects.

Across distinct labels, ranking by $\min(s_1,-s_2)$ gives ROC areas .505 and .525 for CLIP and SigLIP2. We ask Qwen3-VL whether each image shows the subject performing the action, averaging the logit difference between yes and no over both option orders. Ranking by the smaller margin gives .608 $[.570,.650]$ at 8B and .608 $[.573,.648]$ at 32B.

In 979 comparisons, both pairs pass Assign and share one supported image. With ties split, 8B and 32B favor two supported actions in 65.6\% $[58.7,72.1]$ and 68.3\% $[60.7,75.4]$ of cases. Each distinguishes the pairs in 132 cases and favors the correct pair in 66 (70.2\% $[49.8,86.2]$ after weighting).

\paragraph{Sentence frames.} Phrase swaps \citep{aro,crepe} can yield implausible captions \citep{sugarcrepe}. On StorySalon pairs matched for inflection and complement presence (360 pairs, 153 books), CLIP and SigLIP2 retain the original order on 81.6\% and 90.4\% of swaps. On VALSE Actions \citep{valse}, they prefer verified captions for 77.8\% and 88.6\% of 648 verb changes and 71.8\% and 64.8\% of 949 role exchanges.

\section{Characters and Actions in the Script}
\label{app:text}

\paragraph{Participants.}
Stanza \citep{stanza} identifies nominal subjects, heads modified by clauses and nominal roots, including coordinations. For generic roots such as \emph{picture}, we include nominal complements. Each head recurring in these roles on at least two pages defines a column of $Z$. It marks all nominal mentions, even on pages without an eligible action.

\paragraph{Action spans.}
We consider main verbs, verbal modifiers, coordinations and subordinate clauses in order, breaking ties by position. We skip clothing descriptions and generic verbs such as \emph{be} and \emph{show}. The subject may be an explicit nominal, a noun modified by a participle or the subject of a governing predicate. In \emph{a woman wearing a space suit, sitting on a chair}, \emph{sitting} can inherit \emph{woman} through \emph{wearing}.

We include particles, adjacent objects with their modifiers and an immediate adverb other than negation. We exclude discontinuous spans and clauses that strand arguments. When lemmas match, we exchange only complements. Otherwise we inflect the incoming verb. We retain complete rows and require two verb lemmas.

\paragraph{Coverage.}
The 73 Story50 groups cover 710 pages. Evaluation uses UDPipe \citep{udpipe}, independent character lists and single verbs. Of 4,071 pairs, 2,508 fall within one group, 539 span groups, 936 have one grouped page and 88 have neither.

\paragraph{Action separation before and after rendering.} Both parsers agree on the verb heads of 2,210 within-group Story50 pairs and 2,157 held-out Story100 pairs. With the generator's spans and encoder, we count matches by elimination at the first seed. For $R,X,U$, the counts under $q_G$ are $(860,72,0)$ and $(637,29,0)$ respectively. Restricting the contrast to $q_{ij}$ gives $(884,94,7)$ and $(755,45,14)$. Equation~\ref{eq:twoframes} certifies 2,164 and 2,130 pairs. On the 860 Story50 pairs identified under $R$, Adaptive improves Each over NAG by 7.1 points $[3.5,10.4]$ after rendering. With text fixed, adding $d$ changes Each by $2.6$ $[-0.1,5.5]$ points. Equation~\ref{eq:localfit} is feasible on all 710 and 813 grouped pages, with total weight above one on 458 and 547 before normalization.

\section{Generation and Baselines}
\label{app:comparisons}

\paragraph{Matching before subtraction.} Token alignment supports interpolation between prompts \citep{karris,t2talign}. We use it to extrapolate away from a rival. Let $E,V$ encode target and rival tokens at the same padded length. Any row permutation $\Pi$ preserves the norm of $V$, so
\begin{equation}
 \|E-\Pi V\|_F^2=\|E\|_F^2+\|V\|_F^2-2\ip{E}{\Pi V}.
\end{equation}
Matching thus maximizes the sum of paired inner products. In the absence of new masks or positional information, reordering tokens preserves the rival's attention output. For fixed scaled queries $Q$, the keys $K$ and values $W$ undergo the same row permutation. As rowwise softmax $\sigma$ commutes with column permutations,
\begin{align}
 \sigma(QK^\top\Pi^\top)\Pi W
 &=\sigma(QK^\top)\Pi^\top\Pi W\notag\\
 &=\sigma(QK^\top)W.
\end{align}
Thus alignment affects the difference between the two prompts while preserving attention to the rival in isolation.

\paragraph{Attention under a text contrast.} For a fixed query $q$ in a head of width $d$ with linear key projection $W_K$, let $v=W_K^\top q/\sqrt d$. The target logits $z=Ev$ and aligned rival logits $z_b=\Pi_bV_bv$ give softmax weights $a,a_b$. With $\alpha_b=w_b^*/\max(1,\sum_c w_c^*)$, Eq.~\ref{eq:transfer} adds $s=\eta\sum_b\alpha_b(z-z_b)$ to $z$. Since $z-z_b$ equals $\log(a/a_b)$ up to a token-independent constant, the new weights satisfy
\begin{equation}
 a'_\ell\ \propto\ a_\ell\prod_b(a_\ell/a_{b\ell})^{\eta\alpha_b}.
\end{equation}
To bound the change, let $a(t)=\operatorname{softmax}(z+ts)$ and $f(t)=\log\sum_\ell a_\ell e^{ts_\ell}$. Differentiation gives
\begin{align}
 f'(t)&=a(t)^\top s,\notag\\
 f''(t)&=\textstyle\sum_\ell a_\ell(t)s_\ell^2-f'(t)^2\notag\\
 &\le(\max s-\min s)^2/4\le\|s\|^2/2.
\end{align}
We bound the variance by the mean squared distance from the midrange, then use $(x-y)^2\le2(x^2+y^2)$. Averaging $\log(a'_\ell/a_\ell)=s_\ell-f(1)$ under $a'=a(1)$ and integrating by parts with $f(0)=0$ gives
\begin{align}
\mathrm{KL}(a'\Vert a)&=f'(1)-f(1)=\int_0^1tf''(t)\,dt\notag\\
 &\le\tfrac14\|s\|^2\notag\\
 &\le\tfrac{\eta^2\|v\|^2}{4}
 \sum_b\alpha_b\|E-\Pi_bV_b\|_F^2.
\end{align}
Since $\sum_b\alpha_b\le1$, assigning the remaining weight to zero and applying convexity gives $\|s\|^2\le\eta^2\sum_b\alpha_b\|(E-\Pi_bV_b)v\|^2$. Rowwise Cauchy--Schwarz gives the last line. For a fixed query in this head, matching minimizes each term of the attention bound independently.

\paragraph{Generation.}
Complete books use SDXL-Turbo with one-step redraws; paired stories use FLUX.2 Klein 4B at $512\times512$ in four steps. Unless noted, we use $\rho=0.3$, $\kappa=1$, $\eta=1.75$ and adapter weight $0.7$. Except in the CFG control, Story-Iter uses its comic prefix and suffix with no classifier-free guidance, and each book shares one noise sample across pages. We repeat the main comparison with a second sample.

\paragraph{Visual and text baselines.}
Our visual baselines follow StyleAligned \citep{style}, Story-Iter \citep{storyiter} and ELECT \citep{elect}; text baselines follow Sidecar \citep{sidecar}, ReDiStory \citep{redistory} and AcT2I \citep{act2i}. ELECT detects participants with YOLOE \citep{yoloe}, clusters DINOv2 features \citep{dino2} and ranks portraits by confidence, sharpness and area; Sidecar caches states from the first description and inserts them at later mentions; ReDiStory subtracts projections onto other pages' sentence spans; StyleAligned shares first-page keys and values. For ELECT, Sidecar and ReDiStory, reference participant lists are decoded by Qwen3-VL-8B-Instruct \citep{qv}. Cast retrieves the first page with the same cast.

\paragraph{Controlling actions.}
We adapt StoryTailor's AB-SVR \citep{tailor} and NAG \citep{nag} to our action contrasts. AB-SVR reweights circular sentence windows around each page and uses the published spectral schedule. NAG substitutes the rival action maximizing $r_i^\top p_b$ into the target sentence and rescales the corresponding attention output. Both use the same reference $R$ and adapter settings as \method{} and extract actions independently of the evaluation labels.

\section{Scoring Complete Books}
\label{app:measures}

\paragraph{Recurring characters.}
For 1,092 mentions on 928 Story50 pages, we keep Grounding DINO's top box per entity above 0.25. A missed detection fails the pair. Assign and Each use CLIP ViT-B/32 and SigLIP2 B/16. Assign, Each and Full require margins above $10^{-7}$.

Each entity's first scripted mention serves as its anchor \citep{storyiter}. When we detect the anchor and at least one later appearance, we average crop cosines against the anchor over later detections, then entities and books. CLIP-T covers all pages.

For the Fr\'echet distance, the reference is a point mass at the anchor's Inception feature $u$. Let $\bar v$ and $S$ be the mean and sample covariance of the $r$ later crop features. Zero reference covariance removes the cross term, so each entity contributes
\begin{align}
 D&=\|u-\bar v\|^2+\operatorname{tr} S,\notag\\
 \operatorname{tr} S&=\frac{\sum_{j=1}^r\|v_j-\bar v\|^2}{\max(1,r-1)} .
\end{align}
A single later crop gives zero variance. A change in pose can increase the distance even when the character remains recognizable.

\paragraph{Distinguishing the character.}
For each pair $i,j$, foil page $k$ names a different single character. We require three detections and crop cosines $c_{ij}>\max(c_{ik},c_{jk})$ in CLIP and DINOv2-Base \citep{dino2}. We average over $k$, pairs and books in turn. All 5,391 held-out pairs qualify.

\paragraph{Three appearances.} We test verbs in their own frames on both successive pairs in each triple. Over two seeds, Uniform gains 4.3 points over NAG on 142 Story50 triples and 5.4 on 109 held-out triples.

Table~\ref{tab:role} uses two $224\times224$ images side by side for identity. In 28 reciprocal verb edits, the reader's preferred verb for Adaptive changes in both settings 17 times. Four edits pass all actor and verb checks.

\section{Visual Guides and Action Cues}
\label{app:ablations}

\begin{table}[!t]
\centering
\footnotesize
\setlength{\tabcolsep}{2pt}
\begin{tabular*}{\columnwidth}{@{\extracolsep{\fill}}lrrrrr@{}}
\toprule
Variant & aCCS & Each & Next & Frame & Full\\
\midrule
Repeat span & \best{0.8608} & 33.6 & 27.9 & 75.7 & 18.9\\
Match norms & 0.8543 & 36.4 & 30.0 & 78.3 & 22.2\\
Delete span & 0.8245 & 44.3 & 42.5 & 72.9 & 25.5\\
By token index & 0.8360 & 38.1 & 31.9 & 82.6 & 24.7\\
\midrule
$\tau=0$ & 0.8334 & 43.9 & 41.3 & 80.7 & 26.9\\
Shuffled edges & 0.8348 & 43.2 & 41.7 & 79.4 & 26.9\\
Use $R$ & 0.8398 & 42.1 & 39.1 & 80.8 & 26.0\\
Use $X$ & 0.8325 & 42.5 & 37.5 & 78.9 & 26.9\\
Use $X-d$ & 0.8375 & 42.6 & 39.7 & 79.0 & 25.9\\
Equal weights & 0.8373 & 42.5 & 40.7 & 79.8 & 26.1\\
Page deficit & 0.8386 & 43.3 & 42.1 & 79.3 & 27.1\\
Relative only & 0.8289 & 44.0 & 43.1 & 78.7 & 26.6\\
\midrule
$\eta=1$ & 0.8473 & 40.0 & 36.6 & 79.5 & 24.2\\
$\eta=2.3$ & 0.8236 & 44.9 & 43.7 & 79.5 & 26.8\\
\midrule
No image & 0.7960 & \best{53.0} & \best{54.0} & \best{86.1} & 31.2\\
Cues alone & 0.8409 & 37.1 & 31.0 & 84.3 & 24.4\\
Cues, relative & 0.8066 & 51.5 & 47.9 & 79.2 & \best{33.8}\\
With cues & 0.8164 & 51.4 & 47.3 & 80.1 & 33.4\\
\midrule
Adaptive & 0.8353 & 43.7 & 42.4 & 79.6 & 26.6\\
\bottomrule
\end{tabular*}
\caption{Story50 ablations. Frame tests the sentence frame with the verb fixed. Full also tests the verb.}
\label{tab:ablate}
\end{table}

\paragraph{Text and visual guides.}
With the adaptive guide fixed (Table~\ref{tab:ablate}, top), we repeat the action, match revised token norms while retaining the pooled update, delete the action at equal negative weight or skip token alignment.

The guides $R$, $X$ and $X-d$ leave the text update unchanged. \emph{Relative only} drops $d$ from both updates. \emph{Equal weights} splits the total evenly across rivals. \emph{Page deficit} retains $u_i$ and uses $[m_i-Dr_i]_+$ in Eq.~\ref{eq:localfit} for target margins $m_i$.

\paragraph{Action cues.}
We ask Qwen3-VL-8B \citep{qv}, prompted as in AcT2I \citep{act2i}, for a short pose, contact or effect cue for each action. Cues are appended to individual sentences or to each action across frames. \emph{Cues, relative} drops $d$ from both updates. Adding nearby verbs uses equal rival weights. With identical cues, Adaptive leads pooled drafts by 14.7 points $[9.1,20.9]$ on held-out Next.

\paragraph{Choice of rivals.}
\emph{Other books} samples rivals across collections, matching voice, object presence and approximate tail length while excluding both verb lemmas. With $R$ fixed, \emph{All rivals} leads this control by 2.3 points $[-2.0,7.1]$ on held-out Next at equal count. Using the nearest distinct action on each side, \emph{Neighbors} gains 8.3 points $[3.3,14.0]$ with fewer prompts.

\section{Transfer Across Books and Generators}
\label{app:transfer}

\begin{table}[!t]
\centering\footnotesize
\begin{tabular*}{\columnwidth}{@{\extracolsep{\fill}}lrrrrr@{}}
\toprule
Method & T & I & FID & Each & Active\\
\midrule
Prompt & \best{.3165} & .6563 & \best{83.0} & 44.5 & 49.8\\
Story-Iter & .3156 & \best{.6607} & 84.1 & 39.6 & 43.9\\
Pooled & .3125 & .6566 & 84.2 & 36.5 & 40.6\\
Uniform & .3126 & .6564 & 83.6 & 45.5 & 59.5\\
Equal rivals & .3124 & .6564 & 83.6 & \best{46.7} & 61.7\\
Adaptive & .3124 & .6565 & 83.4 & 46.2 & \best{61.9}\\
\bottomrule
\end{tabular*}
\caption{StorySalon. CLIP-T (T), CLIP-I (I) and FID (lower is better) cover 7,018 pages. Each (\%) tests 1,284 pairs in 290 books. Active tests the 611 pairs in 180 books with contrasts on both pages.}
\label{tab:drawsalon}
\end{table}

\paragraph{StorySalon.}
We illustrate all 515 test books from English descriptions. Only CLIP-I and FID use published images. On Each, scored without detection, Adaptive leads Story-Iter by 6.7 points $[3.3,10.2]$ and prompting by 1.8 $[-1.7,5.3]$ (Table~\ref{tab:drawsalon}).

\begin{table*}[t]
\centering
\footnotesize
\begin{tabular*}{\textwidth}{@{\extracolsep{\fill}}lrrrrrrrr@{}}
\toprule
Method & CLIP-T & aCCS & aFID & Miss & Assign & Each & Next & Full\\
\midrule
\multicolumn{9}{@{}l}{\emph{Story100, all twenty books}}\\
Plain prompt & \best{0.3410} & 0.8391 & 225.6 & 1.5 & 77.7 & 35.2 & 28.9 & 21.2\\
Story-Iter, one revision & 0.3389 & 0.8562 & 218.5 & \best{1.2} & 77.7 & 33.0 & 29.9 & 19.3\\
StyleAligned & 0.3329 & \best{0.8668} & \best{201.4} & 2.5 & 72.7 & 25.7 & 24.5 & 13.1\\
Pooled drafts & 0.3353 & 0.8603 & 219.5 & 1.3 & 76.7 & 30.5 & 28.0 & 16.9\\
NAG & 0.3373 & 0.8534 & 225.0 & 1.4 & 80.0 & 36.2 & 35.4 & 22.1\\
\method{}, uniform & 0.3358 & 0.8423 & 237.8 & 1.6 & 85.0 & 44.1 & 44.2 & 28.1\\
\method{}, Split & 0.3360 & 0.8460 & 228.4 & 1.4 & 86.0 & 43.3 & 42.9 & 28.0\\
\method{}, adaptive & 0.3362 & 0.8400 & 236.2 & 1.7 & \best{86.2} & 45.0 & \best{45.0} & 28.6\\
Action cues & 0.3402 & 0.8370 & 230.7 & 1.5 & 78.7 & 37.0 & 31.9 & 23.6\\
Cues with pooled drafts & 0.3369 & 0.8480 & 226.2 & 1.4 & 78.6 & 35.7 & 30.8 & 20.5\\
Cues with adaptive \method{} & 0.3329 & 0.8271 & 251.1 & 1.8 & 85.1 & \best{46.2} & 44.2 & \best{28.7}\\
\midrule
\multicolumn{9}{@{}l}{\emph{Story100, twelve books held out from development and validation}}\\
Plain prompt & \best{0.3461} & 0.8319 & 221.1 & 2.3 & 76.2 & 34.8 & 27.5 & 20.3\\
Story-Iter, one revision & 0.3447 & 0.8518 & 217.6 & \best{2.0} & 75.5 & 32.8 & 30.7 & 18.8\\
StyleAligned & 0.3377 & \best{0.8601} & \best{205.7} & 3.7 & 69.2 & 25.1 & 23.6 & 12.9\\
Pooled drafts & 0.3405 & 0.8574 & 212.0 & \best{2.0} & 75.0 & 31.2 & 28.9 & 17.1\\
NAG & 0.3422 & 0.8506 & 221.3 & 2.2 & 78.1 & 35.3 & 33.2 & 21.5\\
\method{}, uniform & 0.3400 & 0.8399 & 231.8 & 2.3 & 83.6 & 42.7 & \best{43.4} & 26.8\\
\method{}, Split & 0.3409 & 0.8405 & 225.4 & 2.1 & \best{84.9} & 42.2 & 41.9 & 27.1\\
\method{}, adaptive & 0.3402 & 0.8361 & 234.0 & 2.6 & 84.4 & 42.7 & 42.9 & 26.5\\
Action cues & 0.3452 & 0.8292 & 227.1 & 2.3 & 76.5 & 35.9 & 29.9 & 22.5\\
Cues with pooled drafts & 0.3420 & 0.8437 & 224.5 & 2.2 & 76.8 & 35.7 & 28.5 & 20.1\\
Cues with adaptive \method{} & 0.3363 & 0.8228 & 249.6 & 2.5 & 83.3 & \best{45.0} & 43.2 & \best{27.4}\\
\midrule
\multicolumn{9}{@{}l}{\emph{Story50, four-step LCM at $1024\times1024$}}\\
Plain prompt & \best{0.3373} & 0.8323 & 246.2 & \best{1.7} & 79.3 & 28.6 & 24.5 & 16.2\\
Story-Iter, one revision & 0.3359 & \best{0.8562} & \best{198.3} & 2.3 & 76.7 & 25.5 & 20.1 & 13.3\\
Pooled drafts & 0.3324 & 0.8522 & 210.6 & 2.6 & 77.4 & 22.8 & 17.5 & 11.2\\
\method{}, uniform & 0.3353 & 0.8261 & 239.9 & 2.4 & 85.2 & 42.8 & 38.6 & \best{26.1}\\
Equal rival weights & 0.3351 & 0.8255 & 244.0 & 2.3 & \best{86.6} & 43.4 & 39.2 & 21.3\\
\method{}, adaptive & 0.3346 & 0.8200 & 253.7 & 2.6 & 86.2 & \best{43.9} & \best{40.2} & 21.9\\
\midrule
\multicolumn{9}{@{}l}{\emph{Story50, FLUX.2 Klein 4B at $512\times512$}}\\
Plain prompt & 0.3427 & \best{0.8549} & \best{186.0} & 0.3 & 84.8 & 43.9 & 35.8 & 30.1\\
\method{}, uniform & \best{0.3429} & 0.8531 & 188.9 & \best{0.2} & 85.4 & 45.0 & 35.9 & 25.9\\
Equal rival weights & 0.3428 & 0.8540 & 190.0 & 0.3 & 85.5 & 44.5 & 33.5 & 30.5\\
\method{}, adaptive & 0.3427 & 0.8515 & 191.7 & \best{0.2} & 85.0 & 44.7 & 37.0 & 30.6\\
Cue alone & 0.3410 & 0.8521 & 192.9 & \best{0.2} & 86.8 & 46.0 & 36.3 & 26.4\\
Cue with uniform & 0.3413 & 0.8457 & 197.8 & 0.3 & \best{87.6} & \best{47.2} & \best{37.8} & \best{32.7}\\
Cue with equal rivals & 0.3410 & 0.8433 & 198.7 & \best{0.2} & 87.5 & 46.4 & 37.7 & 32.5\\
Cue with adaptive & 0.3406 & 0.8464 & 197.0 & 0.3 & 87.4 & 46.0 & 36.9 & 32.0\\
\bottomrule
\end{tabular*}
\caption{Story100 and other generators. Bold marks the best per block (lower aFID and Miss are better). The first block includes held-out books. Equal weights split the adaptive weight evenly.}
\label{tab:others}
\end{table*}

\paragraph{Data splits.}
Each collection has twice as many books as the published evaluation \citep{storyiter}. We use Story100 books 5, 6, 12 and 20 for development and 3, 4, 7 and 17 for validation (first 40 pages, full books for retrieval). The remaining books contain 5,391 of 10,113 pairs and 215 of 406 successive pairs.

\paragraph{Other generators.}
For LCM-SDXL \citep{lcmsdxl} and FLUX.2 Klein 4B \citep{klein}, we apply the same contrast within each denoising step and use the model's own prompts and step schedule. With uniform weights, cues for both sides improve Full by 6.3 points $[0.3,16.8]$ over cueing targets alone. On Klein, portraits improve identity but lower CLIP-T, and nearby verbs have little effect (Table~\ref{tab:portraits}).

\begin{table*}[t]
\centering\footnotesize
\setlength{\tabcolsep}{1.9pt}
\begin{tabular*}{\textwidth}{@{\extracolsep{\fill}}lrrrr@{\hspace{8pt}}rrrr@{\hspace{8pt}}rrrr@{}}
\toprule
& \multicolumn{4}{c}{Story50} & \multicolumn{4}{c}{Story100} & \multicolumn{4}{c}{Story100, held out}\\
\cmidrule(lr){2-5}\cmidrule(lr){6-9}\cmidrule(lr){10-13}
Klein & T & aCCS & aFID & Miss & T & aCCS & aFID & Miss & T & aCCS & aFID & Miss\\
\midrule
Text & \best{.3431} & .8484 & 200.4 & \best{0.34} & \best{.3427} & .8459 & 180.8 & 1.64 & \best{.3439} & .8470 & 180.4 & 2.73\\
Portrait & .3395 & \best{.8582} & \best{168.9} & 0.44 & .3385 & \best{.8615} & \best{167.4} & \best{1.23} & .3388 & \best{.8656} & \best{160.2} & \best{1.87}\\
+ Verbs & .3402 & .8563 & 175.8 & 0.43 & .3386 & .8599 & 168.6 & 1.32 & .3390 & .8617 & 163.7 & 1.94\\
\bottomrule
\end{tabular*}
\caption{Complete books from the held-out evaluation. T denotes CLIP-T. Lower aFID and Miss are better. Miss covers all entity mentions, including objects.}
\label{tab:portraits}
\end{table*}

\paragraph{Image metrics.}
Table~\ref{tab:image} reports the alignment and appearance metrics for the methods in Table~\ref{tab:story}. Plain prompts and style- or portrait-oriented baselines lead these metrics, while CPVC trades some literal alignment and appearance consistency for action separation.

\begin{table*}[t]
\centering\footnotesize
\begin{tabular*}{\textwidth}{@{\extracolsep{\fill}}lrrrrr@{}}
\toprule
Method & Draws & CLIP-T & aCCS & aFID & Miss\\
\midrule
Plain prompt & 1 & \best{0.3437} & 0.8380 & 230.7 & \best{0.8}\\
StyleAligned & 1 & 0.3366 & 0.8682 & \best{195.1} & 1.5\\
Sidecar & 1 & 0.3370 & 0.8393 & 229.5 & 1.0\\
ReDiStory & 1 & 0.3278 & 0.8376 & 226.1 & 1.8\\
AcT2I & 1 & 0.3347 & 0.8100 & 271.4 & 2.1\\
\midrule
Story-Iter (1) & 2 & 0.3402 & 0.8571 & 225.8 & 1.3\\
Story-Iter (10) & 11 & 0.3333 & 0.8665 & 214.6 & 1.9\\
ELECT & 2 & 0.3210 & \best{0.8789} & 200.1 & 1.9\\
\midrule
Pooled drafts & 2 & 0.3362 & 0.8553 & 226.5 & 1.6\\
AB-SVR (adapted) & 2 & 0.3344 & 0.8413 & 227.3 & 1.5\\
NAG & 2 & 0.3384 & 0.8446 & 235.9 & 1.4\\
\midrule
\method{}, Uniform & 2 & 0.3372 & 0.8317 & 242.0 & 1.2\\
\method{}, Split & 2 & 0.3373 & 0.8460 & 238.9 & 1.4\\
\method{}, Cast & 2 & 0.3336 & 0.8393 & 235.9 & 1.4\\
\method{}, Adaptive & 2 & 0.3371 & 0.8353 & 246.9 & 1.7\\
\midrule
Action cues & 1 & 0.3425 & 0.8409 & 238.7 & \best{0.8}\\
Adaptive with cues & 2 & 0.3342 & 0.8164 & 265.8 & 1.9\\
\bottomrule
\end{tabular*}
\caption{Image-quality and alignment metrics on Story50 (first seed). Draws include drafts; lower aFID and Miss are better. Bold marks the best result per column. These metrics favor plain or style-focused methods; CPVC prioritizes action separation.}
\label{tab:image}
\end{table*}

\section{Additional Evaluations}
\label{app:independent}

\paragraph{Verb choice.} In visual question answering \citep{tifa,dsg}, we test the target and nearest distinct verb (earlier on ties) separately, averaging yes/no logits over both orders.

\paragraph{Across seeds.} Averaged over seeds, Uniform leads the better of NAG and Story-Iter per held-out book by 9.2 points $[5.3,13.2]$ on Next (10 wins, 2 ties).

\paragraph{Repairs.} Detected drafts pass Assign but fail Each on 1,856 Story50 and 2,088 held-out Story100 pairs. Restoring the draft value of $b$ undoes 34.7\% and 38.0\% of Uniform repairs (book means). For repairs robust to restoring $b$ but lost on restoring $g$, Uniform leads NAG by 5.3 $[2.9,7.6]$ and 7.6 $[5.2,10.1]$ points.

\paragraph{Spreads.} The 8B judge compares two rows of adjacent pages ($224\times224$) against the text for characters, actions, setting and continuity \citep{vcm}. We require wins in both orders to limit position bias \citep{ordermatters}. On 975 and 1,167 spreads, net wins over drafts are $-5.8$ and $-7.7$ points for Uniform and $-2.2$ $[-6.4,2.1]$ and $-5.5$ $[-9.6,-1.4]$ for Split. Over three quarters of Split choices reverse.

\paragraph{Identity.} Removing the adapter but retaining Adaptive prompt weights (Story50, 166 pairs) lowers ID by 17.9 points $[9.9,27.1]$ and A+I by 3.4 $[-2.1,11.7]$. With \emph{unclear} and logits averaged over three cyclic orders, Split leads Neighbors by 10.9 $[2.1,21.6]$ and 12.7 $[2.7,23.5]$ points on ID.

\paragraph{Event effects.} Of 390 binary changes in 153 plausible TRIP test stories \citep{trip} (152 aligned), 47 match the next precondition for that entity and attribute. Of 16 such links for openness, 13 omit \emph{open}, \emph{close}, \emph{shut} and their inflections in the later sentence. Four reverse the state.

\section{Following Events Across Scenes}
\label{app:history}
Original tests openness and lighting. Transfer tests fullness, power and inflation. Waving, sitting, kneeling and folding one's arms give way to raising both hands, crouching, lying down and jumping. We fix the actor per pose. Turbo shares a draft made without state cues. Explicit, State and Dual use one, two and three Klein predictions per step. We average logits over both answer orders per $336\times336$ image.

\paragraph{Temporal clauses.} In sets of 64 pairs, the 8B reader resolves 50 original pairs, 62 with \emph{then} and \emph{it}, 64 with unfulfilled requests and one with a fronted \emph{before} clause. It reverses 45 of the latter. Choosing the last verb governing the noun or \emph{it} yields $(64,64,0,0)$. In a post hoc comparison, reordering the \emph{before} clauses reproduces the \emph{then} inputs exactly. The corresponding predictions raise Dual's Joint count from 3 to 117 in 256 trials.

\paragraph{Image judges.} We resample objects 20,000 times. Qwen3-VL-32B-Instruct rescores the Klein images (Table~\ref{tab:reread}). On Turbo, Dual leads State on Joint by 3.9 points $[0.8,7.0]$ on Original and 18.0 $[5.5,31.3]$ on Transfer. Both Check intervals include zero.

\begin{table}[!ht]
\centering\footnotesize
\setlength{\tabcolsep}{1pt}
\begin{tabular*}{\columnwidth}{@{\extracolsep{\fill}}llrr@{}}
\toprule
Reader & Contrast & Original & Transfer\\
\midrule
8B & Explicit $-$ Rule & \best{$41.4\ [16.4,67.2]$} & \best{$27.3\ [15.6,39.1]$}\\
& State $-$ Explicit & \best{$5.5\ [1.6,10.9]$} & $9.4\ [0,21.1]$\\
& Dual $-$ State & $-0.8\ [-3.1,1.6]$ & $0.8\ [-4.7,6.3]$\\
\midrule
32B & Explicit $-$ Rule & \best{$41.4\ [14.8,68.8]$} & \best{$28.9\ [12.5,43.8]$}\\
& State $-$ Explicit & \best{$3.9\ [0.8,8.6]$} & $8.6\ [-0.8,19.5]$\\
& Dual $-$ State & $0.0\ [-3.1,3.1]$ & $-3.1\ [-7.0,2.3]$\\
\bottomrule
\end{tabular*}
\caption{Differences in Joint on identical Klein images (percentage points, paired 95\% intervals).}
\label{tab:reread}
\end{table}

\paragraph{Event order.} Under Rule, 8B assigns both images the same state in 220/256 pairs. Correct pairs exceed reversed pairs by 1.6 percentage points with shared noise and 1.7 across all distinct seed pairs. Explicit yields 48.0 in both settings.

\paragraph{Narrative openings.} The 8B reader resolves 58 of 64 pairs. The last-verb heuristic applies to 20 pairs and resolves none. We select images from Table~\ref{tab:history} by prediction and seed. State raises Joint over Explicit from 96 to 112 of 256 (8B) and 104 to 117 (32B). Adding the true state to the story raises Joint from 27 to 58 but lowers Pose from 174 to 163 (8B).

\paragraph{Three pages.} Without portraits, the event dictionary ignores a distraction, then reverses the state. Page one uses the prompts and seeds from Table~\ref{tab:history}. Rule, Explicit and State pass every pose and state check in both stories on 0, 51 and 64 of 256 pairs. Books, suitcases and chests account for 12 of the 13 net gains.

\begin{table}[!ht]
\centering\footnotesize
\setlength{\tabcolsep}{1pt}
\begin{tabular*}{\columnwidth}{@{\extracolsep{\fill}}lrrrrrr@{}}
\toprule
Klein & State & Pose & Story & Paired & Ref & Both\\
\midrule
Rule & 21 & 52 & 6 & 0 & \best{106} & 4\\
Explicit & 108 & 200 & 84 & 29 & 95 & 30\\
CFG & 109 & 212 & 93 & \best{35} & 91 & 30\\
Pose only & 100 & \best{219} & 86 & 28 & 93 & 30\\
State & 117 & 205 & 95 & \best{35} & 87 & \best{34}\\
Swap & \best{118} & 213 & \best{97} & 34 & 87 & 33\\
\bottomrule
\end{tabular*}
\caption{Explicit reversal. Story tests states, poses and actor identity across three pages (256 stories). Paired requires both stories (128 pairs). Both adds portrait retrieval on every page (Ref) to Story.}

\label{tab:returns}
\end{table}

\paragraph{Shared portraits.} Page two retains the opening prediction and page three follows the reversal. Six identical opening predictions cap Paired at 116/128 with deterministic prompts. For Pose only and Swap, rivals use pose three on pages one and two and pose two on page three. The 8B judge finds a common actor in every sequence.

On Story (Table~\ref{tab:returns}), State and Swap gain 4.3 $[1.2,7.4]$ and 5.1 $[1.2,9.8]$ points over Explicit and 0.8 $[-3.5,5.5]$ and 1.6 $[-4.3,7.8]$ over CFG. Swap leads Pose only by 4.7 points $[0.8,10.2]$ on Paired.

Reversing portrait and answer order, 8B recovers 126--140 of 256 sources from two portraits. Ref uses cosine similarity of DINOv2 class tokens. State leads Explicit on Both by 1.6 points $[0.4,2.7]$ (eight object pairs resampled). With eight similar portraits, Both falls to 2, 8, 9, 6, 6 and 9 in table order.

\paragraph{Human judgments.} We randomly paired two distinct poses with two distinct seeds per object. Two adult raters outside the project participated by private invitation, gave electronic consent and received no payment. We randomized case order per rater and reversed the anonymous rows between raters. Chinese instructions specified the state in each column and a common action. Raters could choose either row, both, neither or \emph{unclear} (zero credit, never chosen). We removed the time limit and added a reminder to ignore lettering during the first session, so raters may have seen different instructions.

Raters agreed in 29/32 cases per question ($\kappa=.83$ for state, $.75$ for pose). On state, both chose Dual alone in 15 cases and neither in 13. Of 50 votes accepting both poses for both methods, 3 credited Rule and 28 Dual on state. Joint counts for Rule and Dual were 2 and 16 for one rater, 1 and 13 for the other and 1 and 12 by consensus. Against pooled Joint votes, Cohen's $\kappa$ was .64 and .47 for 8B and .51 and .65 for 32B.

\paragraph{Lettering.} An AI review identified possible event cues in 22 of 128 images, all from Rule. Table~\ref{tab:human} includes all cases. Excluding cases with these cues leaves 34 votes, with 0 Joint successes for Rule and 13 for Dual. Excluding every possible caption leaves six cases with no Joint successes.

\paragraph{TRIP.} We evaluate all 58 annotated changes in openness across 44 stories. Given text through the event, Klein draws close-ups before and after it (four seeds). The 8B reader recovers both states for 53 changes. Always predicting an opening solves 46. We render both states and select by label or prediction. Four of 16 later uses precede another change. Fifteen require \emph{open}, including all implicit cases. Predicting \emph{open} throughout fails every trajectory.

With predicted states, State improves Flip over Explicit by 4.3 points $[0,9.1]$ at 8B and 3.0 $[-0.5,6.9]$ at 32B (paired story bootstrap).

\begin{table}[!ht]
\centering\footnotesize
\setlength{\tabcolsep}{1.1pt}
\begin{tabular*}{\columnwidth}{@{\extracolsep{\fill}}lrrrrrr@{}}
\toprule
& \multicolumn{3}{c}{8B} & \multicolumn{3}{c}{32B}\\
\cmidrule(lr){2-4}\cmidrule(lr){5-7}
Input & Flip & Use & Omit & Flip & Use & Omit\\
\midrule
Story & 13 & 2 & 2 & 9 & 0 & 0\\
\midrule
Gold, Explicit & 75 & 18 & 16 & 82 & 18 & 16\\
Gold, State & \best{88} & \best{22} & \best{19} & \best{91} & \best{23} & \best{20}\\
\midrule
8B, Explicit & 74 & 18 & 16 & 80 & 18 & 16\\
8B, State & 84 & \best{22} & \best{19} & 87 & 22 & \best{20}\\
\bottomrule
\end{tabular*}
\caption{TRIP. Story asks for the state without specifying it. Flip tests both states (232 trials). Use adds the next confirmed state (64). Omit limits Use to implicit cases (52).}
\label{tab:trip}
\end{table}

\section{Paired Continuations}
\label{app:branches}
We balance requested states within each object. The endings include \emph{He did as asked} and \emph{He ignored the request and left the book alone}. Target tests relevance in both answer orders. A positive or tied verdict triggers the state prediction in both orders. State ties count as errors.

Each pair shares a portrait and three poses. We render both possible states on each page, including for the six pairs with identical opening predictions. Crossing 64 pairs, three pages, two states, two seeds and three renderers gives 2,304 inputs. Each story uses one seed throughout. We resample objects with all seed assignments together.

\paragraph{Premature convergence.} Evaluating Eq.~\ref{eq:merge} on both inputs isolates the update from opening errors. In 64 distractions, 8B Local preserves both states 38 times, predicts the same state for both 25 times and ties once. It preserves both when the character ignores the request in 63 cases and sets the requested state when he complies in 63. The 32B reader preserves both through all distractions and 60 ignored requests and sets the requested state in all 64 cases of compliance. Target and the lexical check skip every distraction and retain both endings.

Of 57 opening pairs read correctly at 8B, Local merges 21 at the distraction and ties once. With State and shared noise, Target helps Local 11.7 points $[1.6,24.2]$ more than Instructed. On requests alone (Req, distinct seeds), with Target and State fixed, Local leads Instructed by 11.7 points $[3.1,21.1]$ at 8B and 12.5 $[4.7,21.1]$ at 32B. With eight portraits the best shared-seed Ref count is two.

\paragraph{Unseen passages.} Per object we use two unrealized actions, two updates per outcome and two distractions involving a similar object. Each passage appears once per position. Both starting states must yield two correct steps.

On familiar properties, 8B Prefix, Local, the lexical check and Target solve 84, 94, 68 and 94 of 128 sequences. The lexical check skips 21 genuine updates. All four solve 79 with new properties. At 32B, counts for familiar and new properties are (104, 116, 82, 114) and (70, 78, 78, 78). With tracking instructions on new properties, Local leads Prefix by 13.3 points $[4.7,21.9]$ at 32B and one sequence at 8B.

\paragraph{Natural trajectories.} We track all recurring entity--attribute pairs in 152 aligned plausible TRIP test stories (2,463 observations). Readers share the first prefix prediction. Local prepends the last predicted state to new sentences. At 8B, Target leads Prefix by 17.8 points $[5.5,30.5]$ on changing paths and trails by 11.2 $[8.3,14.1]$ on stable paths (story bootstrap).

Of 782 stable paths with correct starts, Prefix, Local and Local with Target predict a false change on 55, 149 and 147 paths respectively. Both local methods also tie once. Relative to Target, the property-aware check corrects 126 stable paths and preserves all previously correct ones. On changing paths it corrects one error and introduces 15. Overall it leads Prefix by 3.5 points $[1.5,5.7]$. On paired stories it solves 44 text pairs and 28 image groups with State and shared seeds.

\begin{table}[!ht]
\centering\footnotesize
\setlength{\tabcolsep}{1pt}
\begin{tabular*}{\columnwidth}{@{\extracolsep{\fill}}lrrrr@{}}
\toprule
Second prompt & State & Pose & Joint & Point\\
\midrule
None & 107 & 211 & 81 & 12\\
Empty (CFG) & 109 & 217 & 88 & 8\\
Same pose, opposite & 127 & 214 & \best{103} & 12\\
Earlier event & 116 & 221 & 98 & 5\\
Inverse event & 123 & 219 & 102 & 4\\
Points, same state & 113 & \best{223} & 97 & 7\\
Points, unspecified & 117 & 217 & 94 & \best{3}\\
Points, opposite & \best{128} & 218 & \best{103} & 6\\
\bottomrule
\end{tabular*}
\caption{Klein without a reference (256 pairs, four seeds). Point counts pairs with pointing in either image (lower is better). For pointing rivals, reversing the state improves State by 5.9 points $[0.8,11.7]$ and Joint by 2.3 $[-2.3,7.0]$.}
\label{tab:foils}
\end{table}

\paragraph{Previous picture.} Every first-page State image from the first seed serves as a reference. Page two uses the intended state and a common new seed. With the opposite state in the rival, replacing the new pose with the old improves Joint by 8.6 points $[3.1,14.8]$ and Path by 4.7 $[0.8,8.6]$ at 8B. The 32B gains are 5.5 $[2.3,9.4]$ and 3.9 $[1.6,7.0]$.

\paragraph{Predicted states.} Klein sees its first page for all 128 openings. The 8B model reads text and images. With Local and Target, switching the opposite-state rival from New to Old raises Path from 41 to 48 ($+5.5$ points $[2.3,8.6]$). Requiring portrait retrieval on both pages gives 19 and 21 with two candidates and 7 and 6 with eight. With Old, Prefix, Instructed and Local alone score 47, 45 and 47 on Path.

\paragraph{Free description.} The 8B reader describes the scene, spelling out implicit effects. With the seeds from Table~\ref{tab:foils}, this yields 48 Joint successes in 256 pairs. Given binary 8B predictions, Explicit and State yield 73 and 94. State leads free description by 18.0 points $[5.9,31.3]$.

\paragraph{Action contrast in a case.}
CPVC applies the same idea to actions: placing each verb in both pages' frames separates it from the setting, after which the Uniform guide and prompt contrast move each page toward its own verb. The largest gains appear on drafts that match globally but fail the per-page test.

\end{document}